%% file: main.tex
\documentclass[10pt,twocolumn,letterpaper]{article}

\usepackage[pagenumbers]{cvpr} %

\input{preamble}

\definecolor{cvprblue}{rgb}{0.21,0.49,0.74}
\usepackage[pagebackref,breaklinks,colorlinks,allcolors=cvprblue]{hyperref}
\usepackage[capitalize]{cleveref}  %

\def\confName{CVPR}
\def\confYear{2027}

\title{CamTrace: Emergent Correspondence in Image-to-3D Generators Reveals the Camera Pose}

\author{Oscar Breiner\\
Technical University of Munich\\
{\tt\small oscar.breiner@tum.de}
\and
Angela Dai\\
Technical University of Munich\\
{\tt\small angela.dai@tum.de}
\and
Ronald Clark\\
University of Oxford\\
{\tt\small ronald.clark@cs.ox.ac.uk}
}

\begin{document}
\input{sec/fig/teaser_page1}  %
\input{sec/0_abstract}
\input{sec/1_intro}
\input{sec/2_related}
\input{sec/3_method}

\input{sec/4_experiments}

\input{sec/6_conclusion}
{
    \small
    \section*{Acknowledgments}
    We thank Maximilian Leutschafft and Samet Kocbay for many discussions and for their feedback on this work.
    These conversations helped us sharpen our ideas and question our assumptions.
    We are grateful for their advice and support throughout this project.
}
{
    \small
    \bibliographystyle{ieeenat_fullname}
    \bibliography{main}
}

\makeatletter\def\input@path{{appendix/}}\makeatother
\graphicspath{{fig/}{appendix/fig/}}
\appendix
\crefalias{section}{appendix}\crefalias{subsection}{subappendix}\crefalias{subsubsection}{subsubappendix}
\clearpage
\section{Appendix}
\label{sec:appendix}
\let\section\subsection
\let\subsection\subsubsection
\newcommand{\suppldocname}{appendix}  %
\newcommand{\supplprefix}{A}  %
\setcounter{table}{0}
\setcounter{figure}{0}
\renewcommand{\thetable}{\supplprefix\arabic{table}}
\renewcommand{\thefigure}{\supplprefix\arabic{figure}}
\input{appendix/sec/intro}
\input{appendix/fig/sA_links_float}\def\linksfloatplaced{}
\input{appendix/sec/d_cupid}

\input{appendix/sec/a_emergent}
\def\sizefloatlater{}
\input{appendix/sec/b_ablation}

\input{appendix/fig/sB_size_float}
\input{appendix/sec/seeds}

\input{appendix/sec/c_qual}
\input{appendix/sec/c_qual_figs}

\end{document}

%% file: preamble.tex
\usepackage[T1]{fontenc}

\usepackage{graphicx}
\usepackage{amsmath}
\usepackage{amssymb}
\usepackage{booktabs}
\usepackage{colortbl}  %

\usepackage{tikz}
\usetikzlibrary{arrows.meta,calc,positioning,decorations.pathreplacing}

\usepackage{tabularx}%
\graphicspath{{fig/}}

\usepackage{pifont}

%% file: sec/fig/teaser_page1.tex
\input{sec/fig/teaser_chart}
\def\teaserrows{0/MegaPose/21.7/{ $\cdot$ 21.6\,s}/0,
  1/FoundationPose/20.1/{ $\cdot$ 6.0\,s}/0,
  2/SAM-6D/16.5/{ $\cdot$ 333\,s}/0,
  3/GigaPose/15.9/{ $\cdot$ 33.7\,s}/0,
  4/SAM~3D Pose Output/11.5/{}/0,
  5/CamTrace (ours)/10.3/{ $\cdot$ 0.5\,s}/1}
\newsavebox{\teaserimg}\newlength{\teaserchw}
\twocolumn[{%
\renewcommand\twocolumn[1][]{#1}%
\maketitle
\vspace{-1.4em}
\centerline{\url{https://oscarbreiner.github.io/camtrace/}}  %
\vspace{0.4em}
\begin{center}
  \sbox{\teaserimg}{\includegraphics[width=0.7327\textwidth]{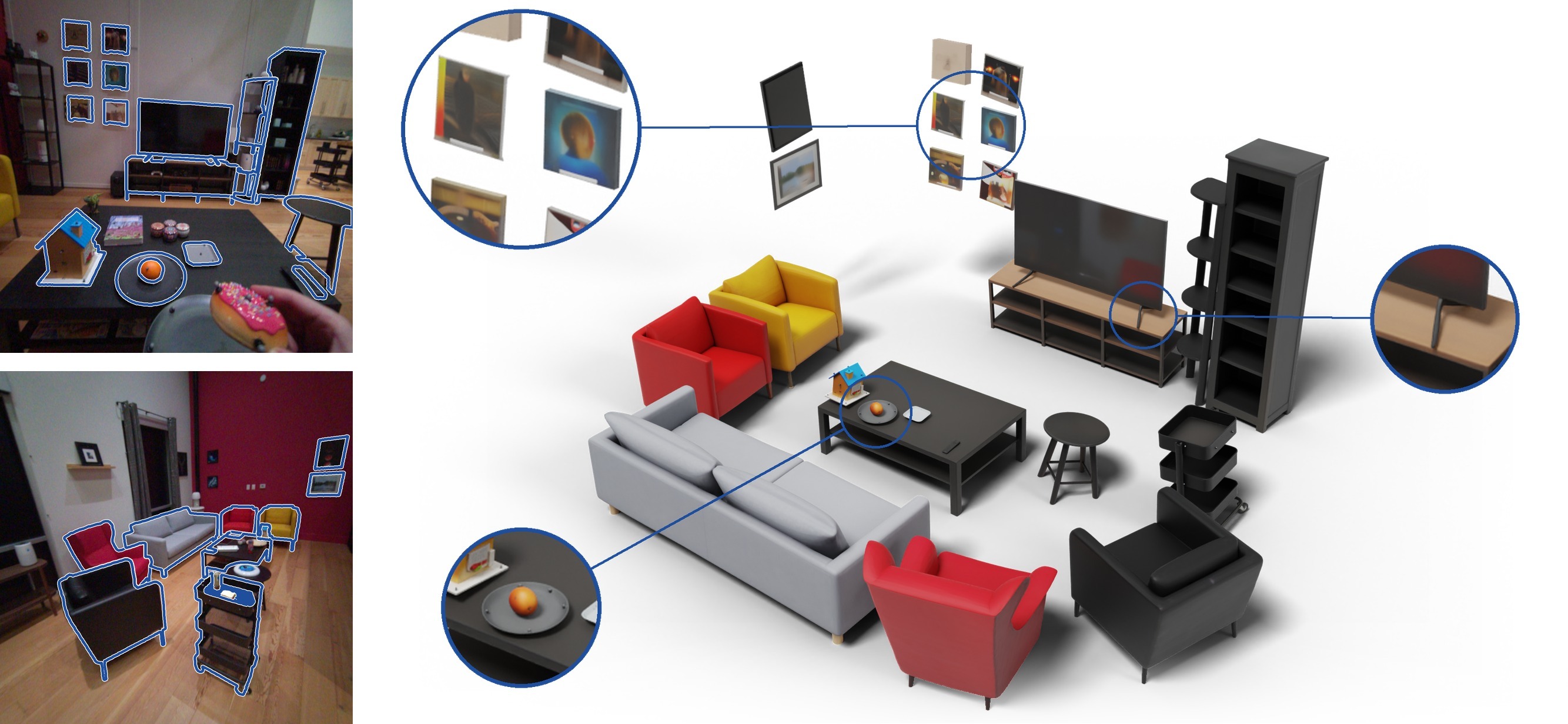}}%
  \setlength{\teaserchw}{\dimexpr\textwidth-\wd\teaserimg\relax}%
  \usebox{\teaserimg}\teaserchart{\teaserchw}{\ht\teaserimg}{Aria Digital Twin (1,014 Instances)}{Rotation Error $\downarrow$ of Generated Mesh Placement}{21.7}
  \captionsetup{type=figure}
  \caption{\textbf{Cross-attention of image-to-3D generators encodes the camera pose.}
  Without training, CamTrace recovers this pose relative to each generated object and places the object in its photo.
  On ADT, it is more accurate and faster than all tested pose estimators (\cref{tab:sam3d_only}).
  We show a SAM~3D scene from two photos joined by their true poses, but CamTrace also applies to other generators such as TRELLIS.}
  \label{fig:teaser_page1}
\end{center}
\vspace{0.5em}
}]

%% file: sec/fig/teaser_chart.tex
\definecolor{tcBlue}{HTML}{1F4E9C}
\colorlet{tcGray}{black!30}
\newcommand{\teaserchart}[5]{%
\begin{tikzpicture}[x=#1, y=#2, inner sep=0pt, outer sep=0pt]
  \path[use as bounding box] (0,0) rectangle (1,1);
  \node[anchor=north east, font=\footnotesize\bfseries] at (1,0.985) {#3};
  \node[anchor=north east, font=\scriptsize] at (1,0.925) {#4};
  \foreach \k/\n/\r/\t/\us in \teaserrows {
    \pgfmathsetmacro{\yy}{0.02 + 0.80*(\k + 0.59)/6.18}
    \pgfmathsetmacro{\xx}{1 - 0.46*\r/#5}
    \ifnum\us=1 \def\bc{tcBlue}\def\tc{tcBlue}\def\nf{\bfseries}\else \def\bc{tcGray}\def\tc{black}\def\nf{}\fi
    \fill[\bc] (\xx, \yy - 0.0401) rectangle (1, \yy + 0.0401);
    \node[anchor=east, font=\scriptsize\nf, text=\tc] at (\xx - 0.015, \yy) {\n\ \ \r$^\circ$\t};
  }
\end{tikzpicture}}

%% file: sec/0_abstract.tex
\begin{abstract}
Voxel-based image-to-3D generators such as TRELLIS produce complete objects in their own coordinate frames, leaving their placement in the input scene unresolved.
We show that their cross-attention already encodes the camera pose needed for placement.
This pose emerges from attention heads that learn to link generated 3D voxels to their projections in the input image, without explicit correspondence supervision.
We introduce CamTrace, a training-free readout that recovers the camera from these emergent 2D--3D correspondences during generation.
First, we rank attention heads by how consistently their links agree with a single camera projection.
This search is performed once per generator, requires no pose labels, and about 20 images suffice.
Second, during generation, we pool correspondences from top-ranking cross-attention heads across flow steps and recover the camera with a PnP-RANSAC-based estimator.
This readout works across all five tested voxel-based generators.
On the real-world benchmarks SA-3DAO and Aria Digital Twin, CamTrace beats all four external pose estimators on every metric with every tested generator.
It reduces rotation error by 11--35\% relative to the strongest of them.
CamTrace also improves on the trained pose output of SAM~3D, our most interesting comparison.
CamTrace requires no rendering and takes 0.5--0.6\,s per object on a single CPU thread, making it appropriate for large-scale or on-device applications.
\end{abstract}

%% file: sec/1_intro.tex
\section{Introduction}
\label{sec:intro}
Reconstructing a 3D scene from a single image enables applications in robotics, augmented reality, and content creation.
These applications require complete, editable objects that can be moved and simulated.
Yet objects in the image may be small, occluded, or cut off by the image boundary.
Reconstruction must therefore solve two coupled problems: recovering each object's complete geometry and placing it consistently within the scene.
This placement requires the camera pose relative to each object, linking its geometry to the input image.
Image-to-3D generators such as TRELLIS~\cite{trellis} and its successors~\cite{trellis2,amodal3r,hi3dgen,sam3d} produce plausible, complete shapes even for occluded objects.
However, they generate each shape in its own ``canonical'' object frame, leaving its pose relative to the camera unknown.
External pose estimators~\cite{megapose,gigapose,foundationpose,sam6d} recover this pose by registering the generated mesh to the image.
However, they are often designed for accurate CAD meshes rather than imperfect generated geometry and take seconds to minutes per object on a GPU.
Alternatively, SAM~3D adds a trained pose output~\cite{sam3d}, while CUPID fine-tunes TRELLIS to predict corresponding image coordinates for each voxel~\cite{cupid}.
Both require pose supervision and training tailored to a specific generator.
These approaches treat camera pose as something the generator must be taught or an external model must recover.
Surprisingly, we show that these generators already encode the camera-to-object pose.
During training, their cross-attention implicitly learns 2D--3D correspondences, without explicit correspondence or pose supervision (\cref{fig:pipeline}).
We propose a cheap, label-free approach to identify the attention heads that best encode the pose by how consistently their correspondences agree with a single camera projection.
Across all five tested generators, we verify that the selected heads nearly match those selected with ground-truth poses.
We then use these correspondences in CamTrace, our novel training-free camera pose estimator.
During generation, it pools them from the selected cross-attention heads across flow steps and recovers the camera with PnP-RANSAC.
An optional monocular depth estimate helps to resolve pitch and yaw and recovers the object scale.
The readout takes 0.5--0.6\,s per object on a CPU and requires no rendering or additional pose model.
We evaluate CamTrace across five voxel-based generators on SA-3DAO~\cite{sam3d} and Aria Digital Twin (ADT)~\cite{adt}.
With every tested generator, it beats all four dedicated pose estimators.
It lowers rotation error by $2.6^\circ$--$6.5^\circ$ relative to the strongest of them.
It also slightly outperforms SAM~3D's trained pose output on both benchmarks.
Two factors may explain these results.
First, CamTrace reuses correspondences formed during generation, so it never matches an imperfect generated mesh to the image.
Second, PnP-RANSAC builds in camera projection as an inductive bias, which learned pose predictors must acquire from data.
The same readout works across all five tested generators.
Our core contributions are:
\begin{itemize}
  \item We show that cross-attention heads in voxel-based image-to-3D generators learn to match 3D voxels to their projected image patches without correspondence or pose supervision. A cheap, label-free search identifies these heads, closely agreeing with ground-truth-based selection on SAM~3D.
  \item We introduce CamTrace, a training-free camera readout that fits the camera to these correspondences with PnP-RANSAC in 0.5--0.6\,s per object on a CPU, without rendering or a separate pose model. An optional monocular depth estimate improves accuracy, while our depth-free variant remains competitive with the strongest depth-free baseline.
  \item An extensive evaluation with five generators and four pose estimators on the real-world datasets SA-3DAO and Aria Digital Twin: on all seven generator--benchmark pairs, CamTrace reduces rotation error by 11--35\% relative to the strongest estimator for that pair.
  Reading emergent correspondences, CamTrace also beats the explicitly trained SAM~3D pose output by 10\%.
\end{itemize}

%% file: sec/2_related.tex
\section{Related work}
\label{sec:related}
\input{sec/fig/pipeline}

\paragraph{Image-to-3D generators.}
Large reconstruction models regress a 3D shape from one image in a single pass~\cite{lrm}.
Because a single image leaves the hidden parts of an object open, recent generators instead sample the shape with a diffusion or flow model in a latent space.
One family uses a set of latent vectors without fixed positions~\cite{vecset,clay,hunyuan3d2,triposg,step1x3d}.
The other family, voxel-based generators such as TRELLIS~\cite{trellis}, places latent tokens on sparse voxels with fixed 3D positions~\cite{trellis2,direct3ds2,amodal3r,hi3dgen,sam3d,cupid,pixal3d}.
Both families mostly return the shape in a canonical object frame, not in the camera frame of the image.
Our readout links each token to an image patch and needs the token's 3D position for the camera fit, so it applies to the voxel-based family.

\paragraph{Object pose for single-image scene reconstruction.}
Scene reconstruction from a single image generates each object and places it in the camera frame of the image~\cite{sam3d,midi}.
Existing methods obtain this placement from a component trained for pose: a separate pose estimator after the generation, or a pose output of the generator itself.

\emph{Scene composition pipelines} add a pose estimator after the generation.
Novel-object pose estimators register a mesh to the image by render-and-compare or by feature matching~\cite{megapose,foundationpose,gigapose,sam6d,foundpose}.
They take an accurate CAD model, the camera intrinsics, and an object mask as input.
FoundationPose and SAM-6D also need a depth map.
If the intrinsics or the depth are missing, a monocular geometry model such as MoGe-2~\cite{moge2} estimates them.
Such a pipeline runs several extra networks and treats pose as something an external model must recover after the generation.

\emph{Layout-aware generators} predict the pose as part of the generation.
SAM~3D adds a pose output trained on pose labels~\cite{sam3d}, and MIDI generates all objects of a scene jointly in one scene frame~\cite{midi}.
Pixal3D and PAD lift image features or a depth map along the camera rays into the 3D grid~\cite{pixal3d,pad}.
CUPID~\cite{cupid} fine-tunes TRELLIS to predict the image coordinate of each voxel, and solves the camera from these supervised 2D--3D correspondences.
Trained on synthetic renders, it uses the camera to align the generated appearance with clean, object-centric input views.
However, we show that the released TRELLIS already holds such correspondences in its cross-attention, without any fine-tuning.
All these layout-aware generators need pose labels, a new architecture, or retraining, and their pose prediction cannot be reused for existing generators.
CamTrace needs none of these: it reads the camera from the generator's own cross-attention without training, and works with all five of our tested generators.

\paragraph{Pose from 2D--3D correspondences.}
Recovering a pose from 2D--3D correspondences with PnP and RANSAC is standard~\cite{epnp,ransac}.
Correspondence-based pose estimators learn to predict a keypoint for each pixel or a surface coordinate of a known object~\cite{pvnet,zebrapose,surfemb}.
This is generally more precise than regressing the pose directly~\cite{pvnet}.
These estimators need dedicated training for their objects.
CamTrace instead reads the correspondences from a pretrained generator, for a shape the generator itself has just created.

\paragraph{Emergent correspondence in learned features.}
Models that never train for correspondence often learn it anyway.
For example, self-supervised ViT and image diffusion features match semantic parts across images~\cite{amir2022deep,dift,hedlin,sddino}.
In video diffusion transformers, a few attention heads track points across frames~\cite{difftrack}.
Similarly, cross-attention maps of text-to-image models localise the words of the prompt~\cite{p2p}.
Probes on frozen features even read depth, normals, and multi-view matches~\cite{probe3d,sd3dscene}.
These works find 2D--2D correspondences or 2D structure inside image or video models.
To select a layer and a timestep, they compare the matches with reference correspondences~\cite{dift,difftrack}.
In contrast, we find 2D--3D correspondences inside a 3D generator, between its voxels and the input image.
Because correct 2D--3D correspondences must all fit a single camera, we can select cross-attention heads that hold them without any labels.
We then recover the camera from these correspondences, more accurately than dedicated pose estimators.

%% file: sec/fig/pipeline.tex
\input{fig/pipeline_assets/eagle_coords}
\def\splituv#1,#2\relax{\def\uu{#1}\def\vv{#2}}
\newcommand{\imgpt}[5]{%
  \expandafter\splituv#5\relax
  \coordinate (#1) at ({#2-#4/2+\uu*#4},{#3+#4/2-\vv*#4});}
\newcommand{\imgptwh}[6]{%
  \expandafter\splituv#6\relax
  \coordinate (#1) at ({#2-#4/2+\uu*#4},{#3+#5/2-\vv*#5});}
\newcommand{\lockicon}[1]{%
  \begin{scope}[shift={#1}]
    \draw[line width=1.1pt, black!55] (-0.07,0.06) arc (180:0:0.07 and 0.1);
    \fill[black!55, rounded corners=0.5pt] (-0.12,-0.1) rectangle (0.12,0.07);
  \end{scope}}
\newcommand{\decoder}[3]{%
  \begin{scope}[shift={#1}]
    \draw[fill=#2, draw=none, rounded corners=4pt] (-0.3,-0.65) -- (0.3,-0.95) -- (0.3,0.95) -- (-0.3,0.65) -- cycle;
    \node[rotate=90, font=\sffamily\footnotesize] at (0,0) {#3};
  \end{scope}}
\newcommand{\noisefill}[3]{%
  \pgfmathtruncatemacro{\ci}{mod(7*#2+13*#3+5*#1+3*#2*#3+#1*#2,6)}%
  \pgfmathtruncatemacro{\lv}{8+8*\ci+ifthenelse(#1==1,-8,0)+ifthenelse(#1==2,10,0)}%
  \def\facecol{black!\lv}}
\newcommand{\noisecube}[2]{%
  \begin{scope}[shift={#1}, x={(#2,0cm)}, y={(0cm,#2)}]
    \foreach \a in {0,...,3} \foreach \b in {0,...,3} {
      \noisefill{0}{\a}{\b}\fill[\facecol, draw=white!70!black, line width=0.3pt] (\a,\b) rectangle ++(1,1);
      \noisefill{1}{\a}{\b}\fill[\facecol, draw=white!70!black, line width=0.3pt] (\a+0.45*\b,4+0.35*\b) -- ++(1,0) -- ++(0.45,0.35) -- ++(-1,0) -- cycle;
      \noisefill{2}{\a}{\b}\fill[\facecol, draw=white!70!black, line width=0.3pt] (4+0.45*\a,\b+0.35*\a) -- ++(0.45,0.35) -- ++(0,1) -- ++(-0.45,-0.35) -- cycle;
    }
  \end{scope}}
\definecolor{qa}{rgb}{0.95,0.50,0.10}
\definecolor{qb}{rgb}{0.12,0.47,0.85}
\definecolor{qc}{rgb}{0.20,0.65,0.25}
\definecolor{camink}{HTML}{1B2A6B}
\definecolor{genL}{HTML}{3B6EA5}%

\begin{figure*}[t]
\centering
\resizebox{\textwidth}{!}{%
\begin{tikzpicture}[font=\sffamily\small, >=Stealth,
  panel/.style={rounded corners=8pt, draw=black!30, fill=black!2, line width=0.6pt},
  title/.style={font=\sffamily\bfseries, anchor=north west, align=left},
  blk/.style={rounded corners=5pt, align=center, font=\sffamily\small},
  arr/.style={->, thick, black!65},
  lbl/.style={font=\sffamily\footnotesize, text=black!75, align=center}]

  \draw[panel] (0,4.0) rectangle (3.2,8.4);
  \draw[panel] (3.45,4.0) rectangle (8.55,8.4);
  \draw[panel] (8.8,4.0) rectangle (16.0,8.4);
  \draw[panel] (16.25,4.0) rectangle (22.0,8.4);
  \node[title] at (0.15,8.3)   {Input image};
  \node[title] at (3.6,8.3)    {Structure generation};
  \node[title] at (8.95,8.3)   {Structured latent generation};
  \node[title] at (16.4,8.3)   {Placement in the 3D scene};

  \node[inner sep=0] at (1.6,6.5) {\includegraphics[width=2.3cm]{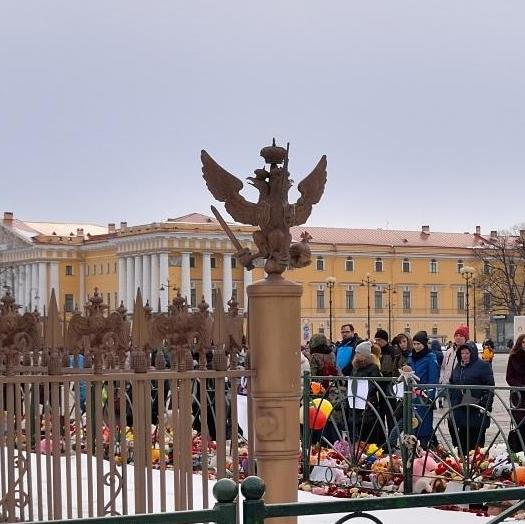}};
  \node[blk, fill=black!12, minimum width=2.6cm, minimum height=0.75cm] (dino) at (1.6,4.65) {};
  \node[font=\sffamily\small, inner sep=0pt] (dinot) at ($(dino.center)+(-0.16,0)$) {DINOv2};%
  \lockicon{($(dinot.east)+(0.20,-0.035)$)}%
  \draw[arr] (1.6,5.32) -- (dino.north);

  \noisecube{(3.6,6.02)}{0.16cm}
  \node[lbl] at (4.07,5.4) {noise};
  \node[blk, fill=black!10, draw=black!35, minimum width=1.2cm, minimum height=2.75cm] (gs) at (5.55,6.375)%
    {{\Large$\mathcal{G}_S$}\\[2pt]\footnotesize frozen};
  \lockicon{(5.90,7.45)}%
  \node[inner sep=0] at (7.6,6.45) {\includegraphics[width=1.55cm]{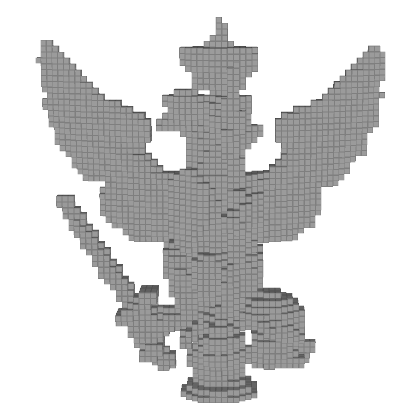}};
  \node[lbl] at (7.6,5.3) {sparse\\occupancy};
  \draw[arr] (4.62,6.45) -- (gs.west |- 0,6.45);
  \draw[arr] (gs.east |- 0,6.45) -- (6.8,6.45);

  \draw[rounded corners=6pt, draw=genL, thick, fill=genL!6] (9.23,5.0) rectangle (14.53,7.75);%
  \node[font=\sffamily\small] at (11.88,7.47) {{\large$\mathcal{G}_L$}\ \ frozen, $T$ flow steps};
  \lockicon{(14.28,7.45)}
  \node[inner sep=0] at (10.03,6.45) {\includegraphics[width=1.2cm]{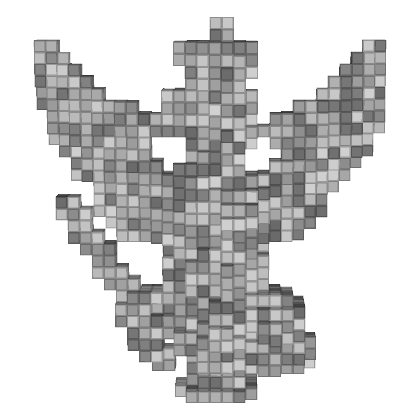}};
  \node[inner sep=0] at (11.88,6.45) {\includegraphics[width=1.2cm]{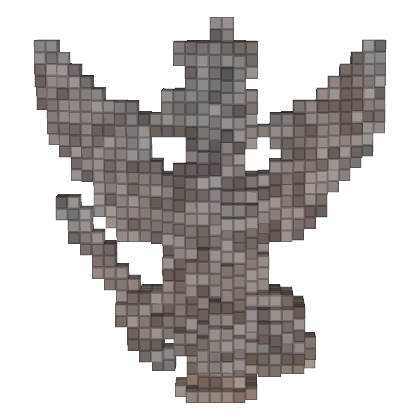}};
  \node[inner sep=0] at (13.73,6.45) {\includegraphics[width=1.2cm]{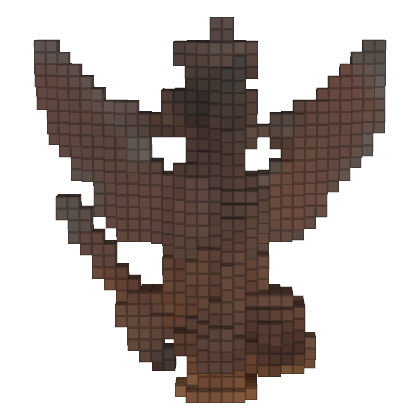}};
  \foreach \x/\f/\l in {10.03/eagle_tok1/{$1$}, 11.88/eagle_tok2/{$n$}, 13.73/eagle_tok3/{$T$}} {
    \node[blk, draw=black!35, fill=white, inner sep=2pt, font=\sffamily\footnotesize] at (\x,5.4) {\l};
  }
  \draw[arr] (10.68,6.45) -- (11.23,6.45);
  \draw[arr] (12.53,6.45) -- (13.08,6.45);
  \draw[arr] (8.42,6.45) -- (9.23,6.45);
  \decoder{(15.26,6.45)}{black!12}{Decoder}
  \draw[arr] (14.53,6.45) -- (14.96,6.45);

  \node[blk, draw=black!45, fill=white, inner sep=2.5pt, font=\sffamily\footnotesize] (xs) at (5.55,4.45) {cross-attention\hspace{0.32cm}};
  \node[blk, draw=genL, very thick, fill=white, inner sep=2.5pt, font=\sffamily\footnotesize] (xl) at (11.88,4.45) {cross-attention\hspace{0.32cm}};
  \lockicon{($(xs.east)+(-0.25,-0.035)$)}%
  \lockicon{($(xl.east)+(-0.25,-0.035)$)}
  \coordinate (split) at (5.55,3.72);
  \draw[thick, black!45] (dino.south) -- (1.6,3.72) -- (split);
  \draw[arr, black!45] (split) -| (xl.south);
  \draw[arr, black!45] (split) -- (xs.south);
  \fill[black!45] (split) circle (0.06);
  \node[blk, fill=white, inner sep=2pt, font=\sffamily\footnotesize, text=black!70] at (3.0,3.72) {image condition};
  \draw[arr] (xs.north) -- (gs.south);
  \draw[arr] (xl.north) -- (11.88,5.0);

  \begin{scope}[yshift=0.45cm]
    \draw[panel, fill=orange!6, draw=orange!70!black, very thick] (0,-2.2) rectangle (22.0,2.9);
    \node[title, text=orange!75!black] at (8.115,2.755) {Camera readout: CamTrace (ours)};%
  \end{scope}
  \draw[orange!70!black, very thick, rounded corners=7pt] ($(xl.south west)+(-0.09,-0.09)$) rectangle ($(xl.north east)+(0.09,0.09)$);
  \draw[orange!70!black, line width=1.2pt, dash pattern=on 0pt off 3pt, line cap=round] ($(xl.south)+(0.65,-0.09)$) -- (12.53,3.35);
  \fill[orange!70!black, draw=white, line width=0.6pt] ($(xl.south)+(0.65,-0.09)$) circle (0.09) (12.53,3.35) circle (0.09);
  \begin{scope}[yshift=0.45cm]
  \foreach \o in {0.32,0.16} {
    \draw[rounded corners=5pt, fill=white, draw=orange!60!black] ({0.4+\o},{-1.95+\o}) rectangle ({7.5+\o},{2.3+\o});
  }
  \draw[rounded corners=5pt, fill=white, draw=orange!70!black, thick] (0.4,-1.95) rectangle (7.5,2.3);
  \node[blk, draw=orange!75!black, thick, fill=white, minimum height=0.5cm, inner xsep=6pt, font=\sffamily\footnotesize] (head) at (3.95,1.85)
    {attention head $h$, step $n$};
  \node[inner sep=0] at (2.0,-0.25) {\includegraphics[width=2.5cm]{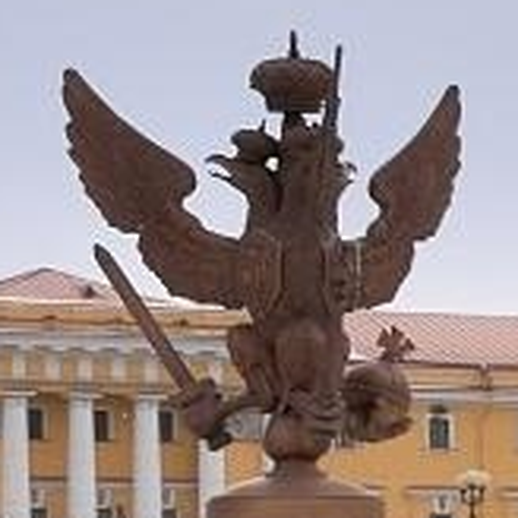}};
  \begin{scope}
    \clip (0.75,-1.5) rectangle (3.25,1.0);
    \foreach \i in {1,...,36} {
      \draw[white, opacity=0.3, line width=0.15pt] ({0.75+\i*2.5/37},-1.5) -- ++(0,2.5);
      \draw[white, opacity=0.3, line width=0.15pt] (0.75,{-1.5+\i*2.5/37}) -- ++(2.5,0);
    }
  \end{scope}
  \node[lbl] at (2.0,-1.72) {image patches};
  \node[inner sep=0] at (5.9,-0.25) {\includegraphics[width=2.5cm]{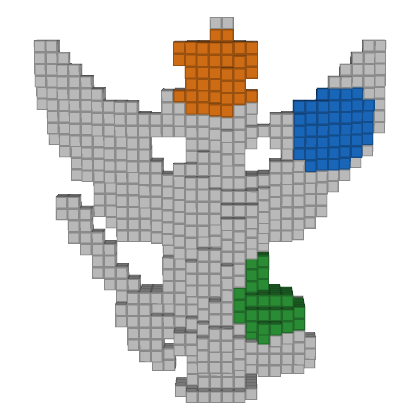}};
  \node[lbl] at (5.9,-1.72) {voxel tokens};
  \draw[arr] (2.0,1.05) |- node[lbl, pos=0.25, left] {key, value} (head.west);
  \draw[arr] (5.9,1.05) |- node[lbl, pos=0.25, right] {query} (head.east);
  \node[lbl, text=black] at (3.95,1.25) {peak = 2D--3D link};
  \imgpt{ta}{5.9}{-0.25}{2.5}{\eqtoka} \imgpt{tb}{5.9}{-0.25}{2.5}{\eqtokb} \imgpt{tc}{5.9}{-0.25}{2.5}{\eqtokc}
  \imgpt{pa}{2.0}{-0.25}{2.5}{\eqpatcha} \imgpt{pb}{2.0}{-0.25}{2.5}{\eqpatchb} \imgpt{pc}{2.0}{-0.25}{2.5}{\eqpatchc}
  \foreach \nm/\q/\b in {a/qa/14, b/qb/10, c/qc/-12} {
    \edef\nblist{\csname eqnbr\nm\endcsname}
    \foreach \cu/\cv/\ku/\kv in \nblist {
      \draw[\q, line width=0.7pt, opacity=0.75, -{Stealth[length=1.7mm]}, shorten >=1.5pt]
        ({4.65+\cu*2.5},{1.0-\cv*2.5}) to[bend right=\b] ({0.75+\ku*2.5},{1.0-\kv*2.5});
      \fill[\q, draw=white, line width=0.3pt] ({4.65+\cu*2.5},{1.0-\cv*2.5}) circle (0.05);
      \draw[\q, line width=0.5pt, draw=white, fill=\q] ({0.75+\ku*2.5-0.08},{1.0-\kv*2.5-0.08}) rectangle ++(0.16,0.16);
    }
  }
  \foreach \nm/\b/\ku/\kv in {a/-8/0.5541/0.4730, b/8/0.5270/0.6081} {
    \edef\nlist{\csname eqnoise\nm\endcsname}
    \foreach \cu/\cv/\ru/\rv in \nlist {
      \draw[black!70, line width=1.0pt, dash pattern=on 2.5pt off 1.5pt, -{Stealth[length=2.2mm]}, shorten >=3pt]
        ({4.65+\cu*2.5},{1.0-\cv*2.5}) to[bend right=\b] ({0.75+\ku*2.5},{1.0-\kv*2.5});
      \fill[black!70, draw=white, line width=0.5pt] ({4.65+\cu*2.5},{1.0-\cv*2.5}) circle (0.08);
      \draw[white, line width=2.6pt] ({0.75+\ku*2.5-0.11},{1.0-\kv*2.5-0.11}) -- ++(0.22,0.22)
        ({0.75+\ku*2.5-0.11},{1.0-\kv*2.5+0.11}) -- ++(0.22,-0.22);
      \draw[red!80!black, line width=1.5pt] ({0.75+\ku*2.5-0.11},{1.0-\kv*2.5-0.11}) -- ++(0.22,0.22)
        ({0.75+\ku*2.5-0.11},{1.0-\kv*2.5+0.11}) -- ++(0.22,-0.22);
    }
  }
  \foreach \t/\p/\q/\b in {ta/pa/qa/14, tb/pb/qb/10, tc/pc/qc/-12} {
    \draw[\q, line width=1.6pt, -{Stealth[length=2.6mm]}, shorten >=1.5pt] (\t) to[bend right=\b] (\p);
    \draw[\q, line width=0.9pt, draw=white, fill=\q] ($(\p)+(-0.11,-0.11)$) rectangle ++(0.22,0.22);
    \fill[\q, draw=white, line width=0.6pt] (\t) circle (0.09);
  }
  \node[lbl, text=black, anchor=west] at (8.05,1.8) {{\Large$\times$}\, $M$ heads $\times$ $N$ flow steps $=$ $M \times N$ maps};

  \begin{scope}[yshift=0.25cm]%
  \node[blk, draw=black!40, fill=white, minimum width=2.6cm, minimum height=2.8cm] (mc) at (9.85,-0.33) {};
  \node[font=\sffamily\footnotesize, text=black] at (9.85,0.75) {mutual check};
  \node[lbl, text=orange!60!black] at (9.85,-1.98) {per map};
  \coordinate (mp) at (9.0,-0.3); \coordinate (mt) at (10.7,-0.3);
  \draw[qb, line width=1.1pt, -{Stealth[length=2mm]}, shorten >=4pt, shorten <=4pt] (mt) to[bend right=45] node[lbl, above=-1pt] {voxel $\to$ patch} (mp);
  \draw[qa, line width=1.1pt, -{Stealth[length=2mm]}, shorten >=4pt, shorten <=4pt] (mp) to[bend right=45] node[lbl, below=-1pt] {patch $\to$ voxel} (mt);
  \draw[black!70, line width=0.6pt, fill=black!15] ($(mp)+(-0.12,-0.12)$) rectangle ++(0.24,0.24);
  \fill[black!45, draw=white, line width=0.5pt] (mt) circle (0.11);
  \node[lbl, text=black] at (9.85,-1.2) {keep if both agree};
  \node[lbl] at (9.85,-1.52) {{\color{red!75!black}$\times$}\, drop the rest};
  \draw[arr] (7.85,-0.1) -- (mc.west |- 0,-0.1);

  \node[blk, draw=black!40, fill=white, minimum width=2.5cm, minimum height=1.3cm, font=\sffamily\footnotesize] (pool) at (12.95,-0.1)
    {pool the links\\of all $M \times N$ maps\\[1pt]{\scriptsize + MoGe-2 depth per link}};
  \draw[arr] (mc.east |- 0,-0.1) -- (pool.west);
  \node[inner sep=0] at (12.2,-1.6) {\includegraphics[width=1.2cm]{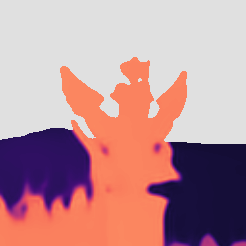}};
  \node[lbl, anchor=west] at (12.85,-1.6) {MoGe-2\\depth map};
  \draw[arr] (12.2,-1.0) -- (12.2,-0.75);

  \node[blk, draw=black!40, fill=white, minimum width=4.5cm, minimum height=3.85cm] (fit) at (16.9,-0.27) {};
  \node[font=\sffamily\footnotesize, text=black] at (16.9,1.4) {joint fit: PnP-RANSAC + LM};
  \draw[arr] (pool.east) -- (pool.east -| fit.west);
  \coordinate (C) at (15.1,-0.85);                %
  \coordinate (U) at (15.9,-0.3);                 %
  \coordinate (Q) at (17.98,1.13);                %
  \coordinate (X) at (17.5,0.0);                  %
  \coordinate (PX) at (15.9,-0.567);              %
  \draw[black!25, line width=0.4pt] (C) -- (16.35,-1.28);                        %
  \draw[black!70, line width=1.1pt] (15.9,-1.25) -- (15.9,0.75);                 %
  \node[lbl, font=\sffamily\scriptsize, anchor=south] at (15.9,0.75) {image};
  \draw[black!55, line width=0.7pt] (C) -- (Q);                                   %
  \draw[black!55, line width=0.6pt, densely dotted] (C) -- (X);                   %
  \draw[camink, fill=camink!25, line width=0.6pt] (C) -- ++(-0.26,0.15) -- ++(0,-0.30) -- cycle;   %
  \draw[black!70, line width=0.5pt, fill=qb] ($(U)+(-0.07,-0.07)$) rectangle ++(0.14,0.14);
  \fill[black!45, draw=white, line width=0.4pt] (PX) circle (0.06);
  \fill[black!45, draw=white, line width=0.5pt] (X) circle (0.09);
  \fill[red!65!orange, draw=white, line width=0.5pt] (Q) circle (0.09);
  \node[lbl, font=\sffamily\scriptsize, anchor=south east, inner sep=1pt] at (15.84,-0.14) {\color{qb!80!black}patch};
  \node[lbl, font=\sffamily\scriptsize, anchor=south, inner sep=3pt] at (X) {voxel};
  \node[lbl, font=\sffamily\scriptsize, anchor=north west, inner sep=1pt] at ($(Q)+(0.08,-0.06)$) {\color{red!65!orange!85!black}MoGe-2};
  \draw[black!30, densely dotted, line width=0.4pt] (15.45,-0.3) -- (U) (15.45,-0.567) -- (PX);%
  \draw[red!75!black, line width=0.8pt, {Bar[width=1.6mm]}-{Bar[width=1.6mm]}] (15.45,-0.3) -- (15.45,-0.567);
  \node[lbl, font=\sffamily\scriptsize, text=red!75!black, anchor=east, inner sep=1pt] at (15.39,-0.44) {$e$};
  \draw[black!35, densely dotted] (X) -- (17.5,-0.9) (Q) -- (17.98,-0.9);
  \draw[red!75!black, line width=0.8pt, {Bar[width=1.6mm]}-{Bar[width=1.6mm]}] (17.5,-0.9) -- (17.98,-0.9);
  \node[lbl, font=\sffamily\scriptsize, text=red!75!black, anchor=north, inner sep=1pt] at (17.74,-0.96) {$d$ (depth)};
  \node[lbl, text=black] at (16.9,-1.58) {RANSAC inlier if $e < \epsilon$ and $d < \delta$};
  \node[lbl] at (16.9,-1.92) {refine with both errors};

  \node[blk, draw=camink, fill=camink!8, thick, minimum width=2.0cm, minimum height=0.9cm, font=\sffamily\footnotesize] (cam) at (20.6,-0.1)
    {camera $R, t$};
  \node[lbl, font=\sffamily\scriptsize] at (20.6,-0.85) {+ scale $s$};
  \draw[arr] (fit.east |- 0,-0.1) -- (cam.west);
  \end{scope}

  \end{scope}

  \node[inner sep=0] at (19.125,5.98) {\includegraphics[width=4.9cm]{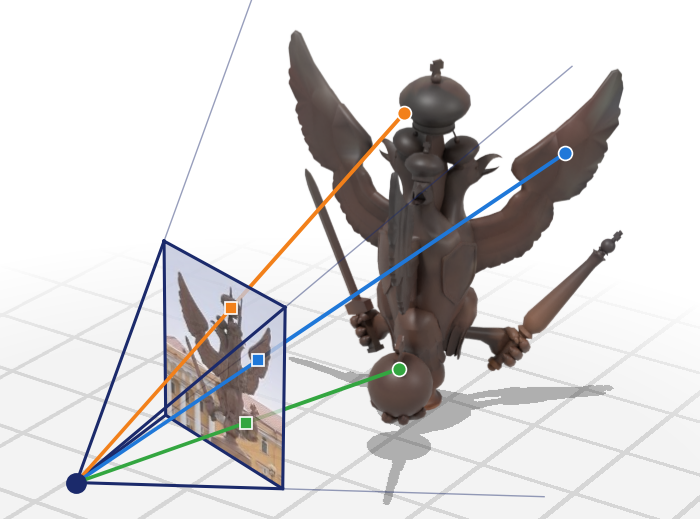}};
  \imgptwh{camdot}{19.125}{5.98}{4.9}{3.6400}{\eqcam}
  \draw[arr] (15.56,6.45) -- (17.0,6.45);
  \draw[->, very thick, camink] (cam.north) -- (cam.north |- 0,3.72) -| ($(camdot)+(0,-0.14)$);
\end{tikzpicture}}
\caption{\textbf{CamTrace turns attention peaks into 2D--3D correspondences and fits the camera to them.}
A voxel and an image patch form a match only if each is the attention peak of the other.
These mutual matches follow the camera projection and filter out many attention sinks and noise.
We pool these correspondences over selected cross-attention heads and flow steps and fit the camera pose and scale with PnP-RANSAC, constrained by MoGe-2 depth.
CamTrace-S replaces the depth information with the object mask (\cref{sec:exp:ablation:depth}).}
\label{fig:pipeline}
\end{figure*}

%% file: fig/pipeline_assets/eagle_coords.tex
\def\eqtoka{0.5127,0.1724}
\def\eqpatcha{0.5811,0.1757}
\def\eqtokb{0.7949,0.3076}
\def\eqpatchb{0.8243,0.3378}
\def\eqtokc{0.6270,0.7085}
\def\eqpatchc{0.6892,0.7162}
\def\eqcam{0.1091,0.9280}
\def\eqnoisea{0.5985/0.8670/0.4459/0.1486}
\def\eqnoiseb{0.4874/0.9211/0.5270/0.1757}
\def\eqnbra{0.5997/0.1433/0.6081/0.1486, 0.5997/0.1724/0.6081/0.1757, 0.5413/0.1444/0.6081/0.1486, 0.5121/0.1444/0.5811/0.1486, 0.5127/0.2014/0.5811/0.2027, 0.5121/0.1738/0.5811/0.1757}
\def\eqnbrb{0.8773/0.2497/0.8514/0.3108, 0.8492/0.2775/0.8514/0.3108, 0.8489/0.3053/0.8514/0.3649, 0.7954/0.2516/0.7973/0.3108, 0.8232/0.2796/0.8243/0.3108, 0.8229/0.3076/0.8514/0.3108}
\def\eqnbrc{0.6278/0.7817/0.7162/0.7432, 0.5989/0.7756/0.6892/0.7432, 0.5990/0.7476/0.6892/0.7162, 0.6562/0.7476/0.7162/0.7162, 0.6276/0.7476/0.7162/0.7432, 0.5989/0.7139/0.6892/0.7162}

%% file: sec/3_method.tex
\section{Method}
\label{sec:method}

Our key observation is that voxel-based image-to-3D generators~\cite{trellis,trellis2,amodal3r,hi3dgen,sam3d} retain the input camera pose in their cross-attention, despite generating shapes in an object frame.
A few attention heads, which we call \emph{camera heads}, link 3D voxels to the image patches they project to.
We introduce a label-free search to identify these heads (\cref{sec:method:heads}) and a training-free readout to recover the camera pose from their 2D--3D links (\cref{sec:method:readout}).
The readout runs entirely on the CPU, reusing the generated shape and scene depth already available in pipelines such as SAM~3D~\cite{sam3d}.

\paragraph{Preliminaries.}
The voxel-based generators we study generate shapes in two flow-matching stages (\cref{fig:pipeline}).
The first predicts a coarse voxel occupancy grid. The second predicts a feature vector for each occupied voxel.
Both stages start from noise and refine their predictions over successive flow steps.
At each step, cross-attention connects 3D tokens to DINOv2~\cite{dinov2} patches of the input image.
Each 3D token $i$ provides a query $\mathbf{q}_i$, and each image patch $j$ provides a key $\mathbf{k}_j$ and a value $\mathbf{v}_j$.
Each attention head aggregates patch values with weights
\begin{equation}
  A_{ij} = \operatorname{softmax}_j\!\left(\frac{\mathbf{q}_i^\top \mathbf{k}_j}{\sqrt{d_k}}\right),
  \label{eq:attn}
\end{equation}
where $d_k$ is the query and key dimension.

\input{sec/method/01_label_free_camera_attention_head_search}

\input{sec/method/02_camera_readout}

%% file: sec/method/01_label_free_camera_attention_head_search.tex
\subsection{Label-free camera head search}
\label{sec:method:heads}

We focus on the second flow-matching stage, since each 3D token corresponds to an occupied voxel there. However, CamTrace works with either stage.
Among the cross-attention heads of the second stage, we search for \emph{camera heads}: heads whose attention peaks link voxels to the image patches onto which they project.
These 2D--3D \emph{links} serve as correspondences for camera pose estimation.
\paragraph{Link directions.}
The cross-attention map $A$ has one row per voxel and one column per patch, and voxels often far outnumber patches.
A link can be read from either side:
\begin{equation}
  \underbrace{i \mapsto \operatorname*{arg\,max}_j A_{ij}}_{\text{3D}\to\text{2D}},
  \qquad
  \underbrace{j \mapsto r(j) = \operatorname*{arg\,max}_i A_{ij}}_{\text{2D}\to\text{3D}},
  \label{eq:link}
\end{equation}
and pairs the voxel $i$, at integer grid coordinates $g_i$, with the patch centre $u_j$.
Ideally, both directions yield correct correspondences.
In practice, however, self-occluded voxels have noisy links: these voxels lie on the far side of the object, hidden by the object itself, and have no patch of their own.
While 3D$\to$2D links include these voxels, we observe that 2D$\to$3D links mostly select visible ones.
We therefore use 2D$\to$3D links to find camera heads.

\paragraph{Head score.}
Each head $h$ produces an attention map $A^{h,n}$ at each flow step $n$.
For each map, we fit a camera to the 2D$\to$3D links using EPnP~\cite{epnp} within RANSAC~\cite{ransac}, with known intrinsics $K$.
We score the map by its inlier fraction, assigning zero if the fitted camera places the object behind the camera.
Camera heads score highly because their links agree with a single projection.
Inconsistent links yield low scores.
We average each head's score over flow steps and a small set of images with object masks but without camera poses (87 here, though 20 suffice; \cref{sec:exp:corr}), then retain the top $M$ heads for camera readout (\cref{fig:screen}a, \cref{sec:method:readout}).
This search requires no ground-truth cameras and runs once per generator.
For SAM~3D, we verify this ranking against true camera poses in \cref{sec:exp:corr}, and for the other four generators in \cref{sec:s:search}.

%% file: sec/method/02_camera_readout.tex
\subsection{Camera recovery from cross-attention}
\label{sec:method:readout}

During generation, we collect attention maps from the top $M$ camera heads (\cref{sec:method:heads}) at $N$ flow steps.
From their 2D--3D links, we recover a rotation $R$, translation $t$, and scale $s$ that place the generated shape in the input camera frame (\cref{fig:pipeline}).
We use intrinsics $K$ to convert image coordinates to camera rays, and scene depth to place objects at a common scale.
Both come from MoGe-2~\cite{moge2}, with known intrinsics used when available.
Our use of depth follows the scene-composition setting of SAM~3D~\cite{sam3d}, which already runs MoGe-2~\cite{moge2}.
We reuse its point map and provide the same scene geometry to all evaluated generators (\cref{sec:exp:scene}).
We also evaluate a depth-free variant (\cref{sec:exp:ablation:depth}).

\paragraph{Filtering 2D--3D correspondences.}
We observe that many voxels, especially self-occluded ones, attend to the same few patches, resembling attention sinks in language and vision transformers~\cite{xiao2024sinks,darcet2024registers}.
To reduce this concentration, we follow the dual softmax of LoFTR~\cite{loftr} and multiply the row softmax $A$ by its column-normalised copy.
For each of the $M \times N$ attention maps, we compute the 3D$\to$2D direction as
\begin{equation}
  P_{ij} = \frac{A_{ij}^2}{\sum_{i'} A_{i'j}}, \qquad f(i) = \operatorname*{arg\,max}_j P_{ij}.
  \label{eq:dual}
\end{equation}
The column sum downweights patches that attract many voxels.
We then keep only links that agree with the reverse link $r(j)$ from \cref{eq:link}.
We consider only patches within the object mask dilated by one patch, and retain a link if its patch selects the original voxel or a neighbour:
\begin{equation}
  \mathcal{L} = \big\{ (i, f(i)) \,:\, \lVert g_{r(f(i))} - g_i \rVert_\infty \le 1 \big\}.
  \label{eq:mutual}
\end{equation}
This is a mutual nearest-neighbour check~\cite{ncnet,loftr}, relaxed by one voxel.
It removes many self-occluded voxels: they select a patch, but that patch rarely selects them back (\cref{sec:method:heads}).

\input{tables/scene_generators_moge}
\input{tables/scene_sam3d_adt_moge}

\paragraph{Fitting one camera across correspondences.}
A single attention map may miss object parts that other maps link correctly.
We therefore combine the mutual links from all $M \times N$ maps, count each voxel--patch pair once, and fit a single camera.
We use $M=8$ heads and $N=4$ flow steps, \ie, 32 maps, for every generator, with the steps spread evenly over the first half of the flow steps.
Even with these pooled links, small pitch and yaw rotations barely change the projection (\cref{sec:exp:limits}).
Depth separates them, since such a rotation moves one side of the object closer to the camera.
We fit the camera so that linked voxels agree with their image patches in both position and depth.
For a link $(i,j)$, $x_i$ is the voxel's 3D position, $u_j$ is the patch centre, and $D_j$ is the MoGe-2 depth at that centre.
We discard links outside the object mask or without valid depth.
The two errors are
\begin{equation}
  e_{ij} = \big\lVert \pi\big(K(R x_i + t)\big) - u_j \big\rVert,
  \qquad
  d_{ij} = \big|s z_i - D_j\big|,
  \label{eq:joint_err}
\end{equation}
where $\pi$ projects to image coordinates and $z_i$ is the depth of the transformed voxel $R x_i+t$.
The scale $s$ aligns voxel depths with MoGe-2 depths and is fitted together with the camera pose $(R,t)$.
It does not enter $e_{ij}$, because scaling a point in the camera frame leaves its projection unchanged.

We use RANSAC~\cite{ransac} to handle incorrect links.
Each of 2,000 trials samples four links, estimates $(R,t)$ with AP3P~\cite{ap3p} and known intrinsics $K$, and sets $s$ to the median ratio $D_j/z_i$ of the sample.
A link supports the camera if its voxel is in front of it and both errors are below their thresholds: $e_{ij}<\epsilon$ and $d_{ij}<\delta$.
We refine the camera with the most supporting links by minimising
\begin{equation}
  (\hat{R},\hat{t},\hat{s}) = \operatorname*{arg\,min}_{R,\,t,\,s}
  \sum_{(i,j)\in\mathcal{I}}
  \left(
    \frac{e_{ij}^2}{\epsilon^2}
    + \frac{d_{ij}^2}{\delta^2}
  \right),
  \label{eq:joint}
\end{equation}
where $\mathcal{I}$ is the set of supporting links.
We run two rounds of Levenberg--Marquardt (LM) and update $\mathcal{I}$ after each round.

The thresholds also normalise the two errors, so no separate weight is needed.
We allow a reprojection error of $\epsilon=1.5$ patch widths and a depth error of $\delta=10\%$ of the object's estimated 3D extent.
The fit requires no rendering and runs entirely on the CPU.
We retain $(R,t)$ and set the final object size using the same depth-based rule for all methods, so that all methods differ only in their pose (\cref{sec:exp:scene}).

Recovering pose from correspondences with PnP is standard.
The distinction is where the correspondences come from: prior methods learn them explicitly~\cite{pvnet,zebrapose,surfemb}, whereas we read them from a pretrained generator.

\paragraph{Without depth.}
When no depth is available, the variant CamTrace-S (silhouette) uses the object mask in place of the depth at both steps.
RANSAC weights the support of each camera by the IoU of its silhouette with the mask, and the refinement replaces the depth error by the distance between the projected shape and the mask.
We evaluate CamTrace-S in the ablation (\cref{sec:exp:ablation:depth}).

%% file: tables/scene_generators_moge.tex
\begin{table*}[t]
\centering
\footnotesize
\setlength{\tabcolsep}{3.8pt}%
\definecolor{oursBg}{HTML}{E3EAF6}%
\newcolumntype{S}{p{5pt}}%
\newcolumntype{G}{>{\columncolor{black!6}}c}%
\begin{tabular}{l S cc S cc S cc S cc S GG cc}
\toprule
\textbf{SA-3DAO Benchmark} & & \multicolumn{2}{c}{TRELLIS~\cite{trellis}} & & \multicolumn{2}{c}{TRELLIS.2~\cite{trellis2}} & & \multicolumn{2}{c}{Amodal3R~\cite{amodal3r}} & & \multicolumn{2}{c}{Hi3DGen~\cite{hi3dgen}} & & \multicolumn{2}{>{\columncolor{black!6}}c}{SAM~3D~\cite{sam3d}} & Time & Device \\
\cmidrule(lr){3-4} \cmidrule(lr){6-7} \cmidrule(lr){9-10} \cmidrule(lr){12-13} \cmidrule(lr){15-16} \cmidrule(lr){17-17} \cmidrule(l){18-18}
Pose Method & & \shortstack{ADD-S\\@0.1$\uparrow$} & Rot$\downarrow$ & & \shortstack{ADD-S\\@0.1$\uparrow$} & Rot$\downarrow$ & & \shortstack{ADD-S\\@0.1$\uparrow$} & Rot$\downarrow$ & & \shortstack{ADD-S\\@0.1$\uparrow$} & Rot$\downarrow$ & & \shortstack{ADD-S\\@0.1$\uparrow$} & Rot$\downarrow$ & s$\downarrow$ & \\
\midrule
\multicolumn{14}{l}{\emph{Generator + pose estimator}} & & & & \\
MegaPose~\cite{megapose} & & 0.52 & 34.6 & & 0.47 & 36.0 & & 0.63 & 34.1 & & 0.57 & 34.4 & & 0.66 & 30.3 & 6.5 & GPU \\
GigaPose~\cite{gigapose} & & \underline{0.54} & 33.4 & & 0.48 & \underline{34.7} & & \underline{0.66} & \underline{28.6} & & \underline{0.65} & \underline{27.9} & & \underline{0.72} & 23.4 & 33.5 & GPU \\
FoundationPose~\cite{foundationpose} & & 0.43 & 39.0 & & 0.45 & 37.0 & & 0.49 & 36.1 & & 0.46 & 36.9 & & 0.51 & 30.9 & \underline{6.4} & GPU \\
SAM-6D~\cite{sam6d} & & 0.51 & \underline{32.8} & & \underline{0.49} & 35.1 & & 0.55 & 36.0 & & 0.53 & 34.9 & & 0.58 & 30.5 & 331 & GPU \\
\midrule
\multicolumn{14}{l}{\emph{Generator only}} & & & & \\
SAM~3D pose output~\cite{sam3d} & & -- & -- & & -- & -- & & -- & -- & & -- & -- & & \underline{0.72} & \underline{18.8} & -- & -- \\
\rowcolor{oursBg}
Ours: CamTrace & & \textbf{0.61} & \textbf{29.1} & & \textbf{0.61} & \textbf{30.8} & & \textbf{0.68} & \textbf{25.3} & & \textbf{0.69} & \textbf{23.4} & & \textbf{0.78} & \textbf{16.9} & \textbf{0.6} & CPU \\
\bottomrule
\end{tabular}
\caption{\textbf{Object pose accuracy on SA-3DAO, averaged over five generation seeds.}
CamTrace is best for all tested generators on both metrics.
It is not only more accurate but also runs in under a second per object on a CPU, making it a practical choice for real-world applications.
Scored on each seed separately, CamTrace is best in 45 of 50 cases (five generators, five seeds, two metrics) and a close second in the other five (\cref{fig:s:seeds}). Rot: ICP-Rot ($^\circ$). Time: median seconds per object.}
\label{tab:model_agnostic}
\end{table*}

%% file: tables/scene_sam3d_adt_moge.tex
\begin{table*}[t]
\centering
\footnotesize
\setlength{\tabcolsep}{3.65pt}%
\definecolor{oursBg}{HTML}{E3EAF6}%
\newcolumntype{S}{p{5pt}}%
\newcolumntype{G}{>{\columncolor{black!6}}c}%
\begin{tabular}{l S cccc S GGGG cc}
\toprule
\textbf{Aria Digital Twin (ADT)} & & \multicolumn{4}{c}{Amodal3R~\cite{amodal3r}} & & \multicolumn{4}{>{\columncolor{black!6}}c}{SAM~3D~\cite{sam3d}} & Time & Device \\
\cmidrule(lr){3-6} \cmidrule(lr){8-11}
Pose Method & & ADD-S@0.1$\uparrow$ & ICP-Rot$\downarrow$ & ADD-S$\downarrow$ & 3D IoU$\uparrow$ & & ADD-S@0.1$\uparrow$ & ICP-Rot$\downarrow$ & ADD-S$\downarrow$ & 3D IoU$\uparrow$ & s$\downarrow$ & \\
\midrule
\multicolumn{7}{l}{\emph{Generator + pose estimator}} & & & & & & \\
MegaPose & & 0.689 & 30.4 & 0.082 & 0.494 & & 0.842 & 21.7 & 0.057 & 0.597 & 21.6 & GPU \\
GigaPose & & \underline{0.751} & 24.7 & \underline{0.075} & \underline{0.515} & & 0.902 & 15.9 & \underline{0.046} & \underline{0.630} & 33.7 & GPU \\
FoundationPose & & 0.570 & 27.2 & 0.142 & 0.407 & & 0.695 & 20.1 & 0.114 & 0.505 & \underline{6.0} & GPU \\
SAM-6D & & 0.670 & \underline{22.5} & 0.148 & 0.429 & & 0.734 & 16.5 & 0.126 & 0.512 & 333 & GPU \\
\midrule
\multicolumn{7}{l}{\emph{Generator only}} & & & & & & \\
SAM~3D pose output~\cite{sam3d} & & -- & -- & -- & -- & & \underline{0.925} & \underline{11.5} & 0.048 & 0.579 & -- & -- \\
\rowcolor{oursBg}
Ours: CamTrace & & \textbf{0.817} & \textbf{19.9} & \textbf{0.061} & \textbf{0.533} & & \textbf{0.946} & \textbf{10.3} & \textbf{0.038} & \textbf{0.637} & \textbf{0.5} & CPU \\
\bottomrule
\end{tabular}
\caption{\textbf{Object pose accuracy on ADT.}
CamTrace is best on every metric and also beats the trained pose output of SAM~3D.
Scores cover the instances on which every method returns a pose: 1{,}024 of 1{,}031 for Amodal3R and 1{,}014 for SAM~3D.
With this many instances, one generation seed suffices. Time: median seconds per object.}
\label{tab:sam3d_only}
\end{table*}

%% file: sec/4_experiments.tex
\section{Experiments}
\label{sec:experiments}

We first check that the label-free search finds heads that encode the camera (\cref{sec:exp:corr}).
We then use CamTrace to place generated objects in real scenes and compare it with pose estimators and with the trained pose output of SAM~3D (\cref{sec:exp:scene}).
Finally, we ablate the design choices of CamTrace (\cref{sec:exp:ablation}) and show where its remaining error lies (\cref{sec:exp:limits}).

\input{sec/experiments/00_attention_correspondence}

\input{sec/experiments/01_scene_composition}
\input{sec/experiments/04_ablation}

\input{sec/experiments/05_limitations}

%% file: sec/experiments/00_attention_correspondence.tex
\subsection{Camera heads and their links in SAM~3D}
\label{sec:exp:corr}
In this section, we use SAM~3D as a representative example to test whether the label-free search identifies heads that recover accurate cameras.
\Cref{sec:s:search} repeats this test for the other four generators, with similar results.
We select and analyse cross-attention heads on a held-out set of 87 object instances from ADT recordings excluded from the test sets.

\paragraph{Camera information is concentrated in a few heads.}
Among the 384 stage-2 cross-attention heads of SAM~3D, a small group has a much higher label-free score, the inlier fraction of \cref{sec:method:heads} (\cref{fig:screen}a).
The best head has an inlier fraction of 39\%, compared with a median of 10\% over all 384 heads.
The top eight heads span seven of the 24 blocks, motivating selection of individual heads rather than whole layers.

\paragraph{The label-free ranking agrees with pose accuracy.}
To validate the ranking, we compare the camera of each head with the true camera (\cref{fig:screen}b).
The true poses come from ADT, which tracks every object with motion capture and provides its mesh~\cite{adt}.
For each image, we place the generated shape with the camera of the head and measure ICP-Rot, the rotation metric of the SAM~3D benchmark (\cref{sec:exp:scene}).
A head is accurate on an image if ICP-Rot is below $15^\circ$.
The eight heads selected without pose labels share six heads with the eight heads selected with true poses, while the median accuracy over all 384 heads is only 5.1\%.

\paragraph{Twenty images suffice for head selection.}
We repeat the search on 500 random subsets of 20 images and evaluate the selected heads on all 87 images.
Their heads are accurate on 45.8\% of the images on average, close to the eight heads selected with true poses (\cref{tab:s:screen}).
For SAM~3D, 20 images with object masks are therefore sufficient to identify useful camera heads without pose labels.

\input{sec/fig/screen}

%% file: sec/fig/screen.tex
\begin{figure}[t]
\centering
\includegraphics[width=\columnwidth]{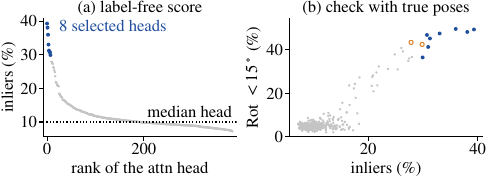}
\caption{\textbf{The label-free ranking selects attention heads nearly as accurate as those ranked with true poses.}
(a)~Each head is scored by the share of its correspondences that fit one camera (RANSAC inliers). Only a few heads score far above the median.
(b)~Heads with higher scores give more accurate cameras, so the label-free ranking closely matches the ranking with true poses. \Cref{fig:s:screen} shows similar results for the other four generators.}
\label{fig:screen}
\end{figure}

%% file: sec/experiments/01_scene_composition.tex
\subsection{3D scene reconstruction}
\label{sec:exp:scene}
\input{sec/fig/qual_final}

To compose a 3D scene, each generated object must be placed at the right position, orientation, and scale.
We therefore evaluate CamTrace as the placement step of a scene reconstruction pipeline, where it replaces either a separate pose estimator or the trained pose output of SAM~3D.
Our setup follows the layout evaluation of SAM~3D~\cite{sam3d}, using the same two datasets, metrics, and pipeline baselines, with additional pose estimators and generators.
The SAM~3D paper does not fully specify its pipeline and evaluation protocol, so we define our own setup below, and our results are not directly comparable to those in~\cite{sam3d}.

\paragraph{Datasets.}
SA-3DAO~\cite{sam3d} pairs real images with artist-made meshes that are aligned to the image.
We use 90 of its 100 public objects.
Seven objects have no true pose, and three have a wrong annotation: one sits on the wrong scene object, one is offset from the mask, and one has the wrong scale.
Aria Digital Twin (ADT)~\cite{adt} contains recordings of real apartments captured with Aria glasses.
Each frame shows many objects, and every object has a scanned mesh and a tracked pose.
SAM~3D does not release its 1{,}027 ADT instances (one object in one frame each), so we draw our own split of similar size, with 1{,}031 instances of 150 objects from two frames in each of 41 recordings.
Each selected frame shows at least 10 objects that are at least half visible and at least 64 pixels wide.

\paragraph{Protocol.}
All methods estimate the pose of the same generated mesh using the true intrinsics $K$ and the object mask.
A generation seed fixes the random noise from which the generator starts, so one image can yield different meshes.
SA-3DAO is small, so we run every generator on it with five seeds and report the mean.
On ADT, which has over ten times as many instances, we use one seed.
We provide depth estimated by MoGe-2~\cite{moge2}, reserving dataset depth for evaluation because depth is generally unavailable from a single image in practice.
By contrast, the SAM~3D paper provides near-true dataset depth to SAM~3D without specifying whether other methods also receive it.
All pose estimators use their published weights and settings, with the given mask replacing their object detector.
MegaPose~\cite{megapose} and GigaPose~\cite{gigapose} use only RGB, comparing the image with mesh renderings at candidate poses or with rendered templates.
FoundationPose~\cite{foundationpose} and SAM-6D~\cite{sam6d} require the RGB-D image and mesh to share one scale, so we rescale the MoGe-2 depth until the observed object matches the size of the generated mesh.
To remove absolute scale estimation from the comparison, we scale every posed mesh about the camera centre by the median ratio of dataset depth to rendered mesh depth within the object mask.
This changes size and distance together, preserving rotation and image projection.
Unlike these baselines, CamTrace and the SAM~3D pose output require neither rendered templates nor render-and-compare refinement.
We time each method per object on one thread of an AMD EPYC 9455 (CPU) or one NVIDIA H200 NVL (GPU).

\paragraph{Metrics.}
Generated and ground-truth meshes may use different object coordinate frames, so we compare the placed meshes in the image's camera frame instead of their camera poses.
ICP-Rot ($\downarrow$) is the rotation that ICP needs to align the two meshes, which reduces the influence of shape differences.
ADD-S ($\downarrow$) is their bidirectional mean closest-point distance, normalised by twice the ground-truth mesh diameter.
ADD-S@0.1 ($\uparrow$) is the fraction of objects with ADD-S below 0.1, which limits the influence of large errors.
3D IoU ($\uparrow$) is the overlap of their axis-aligned bounding boxes.
An object has no valid score when its generated mesh is invalid, the pose estimator fails, or ICP-Rot is undefined because the placed mesh does not overlap the object mask or ICP finds fewer than three point pairs.
Within each table, we evaluate all methods on the same objects with valid results from every method, ensuring that excluding difficult objects cannot improve an individual method's average.
Such failures are rare.
On SA-3DAO (\cref{tab:model_agnostic}), summed over the five seeds, SAM-6D fails on 43 of 2{,}250 object--generator--seed combinations, GigaPose on 27, and FoundationPose on 10, mostly with TRELLIS.2.
On ADT (\cref{tab:sam3d_only}), SAM-6D fails on 22 of 2{,}062 pairs and FoundationPose on 5.

\paragraph{CamTrace beats every pose estimator with every generator.}
CamTrace ranks first in all 18 generator--metric pairs (\cref{tab:model_agnostic,tab:sam3d_only}, examples in \cref{fig:qual_final}).
Relative to the best external pose estimator for each generator, CamTrace lowers mean ICP-Rot by $3.3^\circ$ to $6.5^\circ$ (11--28\%) on all five SA-3DAO generators and by $2.6^\circ$ to $5.6^\circ$ (12--35\%) on both ADT generators.
The ranking also holds within single seeds: against the four pose estimators and the SAM~3D pose output, CamTrace ranks first in 45 of the 50 SA-3DAO generator--seed--metric combinations and a close second in the other five (\cref{fig:s:seeds}).
These gains may stem from how each method matches the generated shape to the image.
FoundationPose~\cite{foundationpose}, GigaPose~\cite{gigapose}, SAM-6D~\cite{sam6d}, and MegaPose~\cite{megapose} register the finished mesh to the image, which becomes harder when the mesh differs from the observed object.
CamTrace reuses voxel--patch correspondences formed during generation (\cref{sec:method:readout}), which may make it less sensitive to these shape errors.
CamTrace is also 10 to 660 times faster than the external estimators and runs on one CPU thread instead of a GPU.
\paragraph{Placement accuracy varies with the generator.}
The TRELLIS~\cite{trellis} and TRELLIS.2~\cite{trellis2} generators generally yield the weakest ADD-S@0.1 results, while every method achieves its lowest mean ICP-Rot on SAM~3D (\cref{tab:model_agnostic}).
Two differences among the generators may help explain this pattern.
Hi3DGen uses predicted surface normals~\cite{hi3dgen}, and SAM~3D uses a MoGe-2~\cite{moge2} point map~\cite{sam3d}, giving both an explicit geometric cue during generation.
SAM~3D and Amodal3R~\cite{amodal3r} also train on occluded objects, whereas the other three train only on clean renders of isolated objects.
SAM~3D thus has both a geometric cue and occlusion training, while TRELLIS and TRELLIS.2 have neither.

\paragraph{CamTrace beats the trained pose output of SAM~3D.}
SAM~3D is the only evaluated generator that predicts the pose: its geometry model generates the rotation, translation, and scale jointly with the coarse shape and learns them from pose labels~\cite{sam3d}, which makes this output the strongest baseline.
CamTrace needs no such training, because it fits the camera with PnP-RANSAC to the correspondences that SAM~3D already encodes in its cross-attention.
PnP-RANSAC builds in camera projection as an inductive bias, which the SAM~3D pose output must acquire from data.
This may explain why CamTrace beats the pose output on both benchmarks, with a lower mean ICP-Rot and more objects within the ADD-S@0.1 tolerance (\cref{tab:model_agnostic,tab:sam3d_only}).
On SA-3DAO, it does so in four of the five generation seeds (\cref{sec:s:seeds}).

%% file: sec/fig/qual_final.tex
\newlength{\qualw}\setlength{\qualw}{0.92\textwidth}
\newcommand{\qualheadone}[1]{\makebox[0.1667\qualw][c]{\footnotesize #1}}
\begin{figure*}[t]
\centering
\makebox[0.3333\qualw]{}\parbox[b]{0.6667\qualw}{\centering\footnotesize\bfseries SAM~3D: CamTrace against pose estimators\par\vspace{2pt}\hrule}\\[2pt]
\qualheadone{Input}\qualheadone{SAM~3D Mesh}\qualheadone{FoundationPose}\qualheadone{GigaPose}\qualheadone{SAM~3D Pose Output}\qualheadone{CamTrace (ours)}\\[-1pt]
\makebox[\qualw][l]{\footnotesize\itshape ADT}\\[1pt]
\includegraphics[width=\qualw]{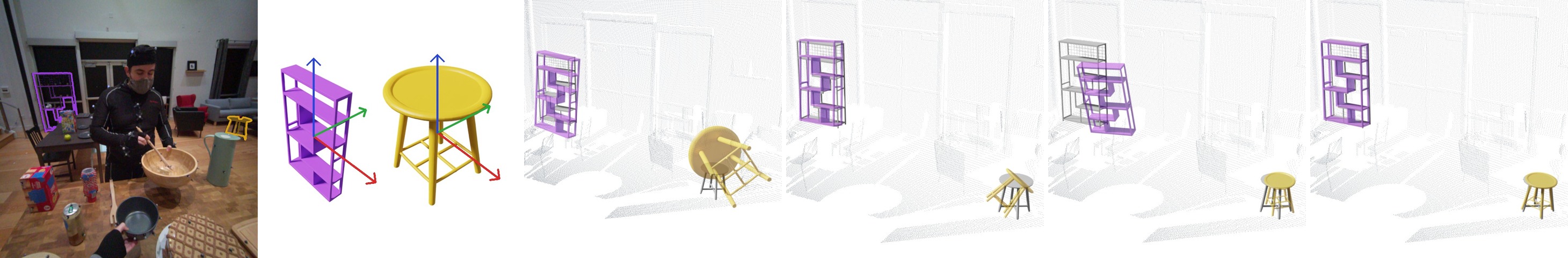}\\[3pt]
\includegraphics[width=\qualw]{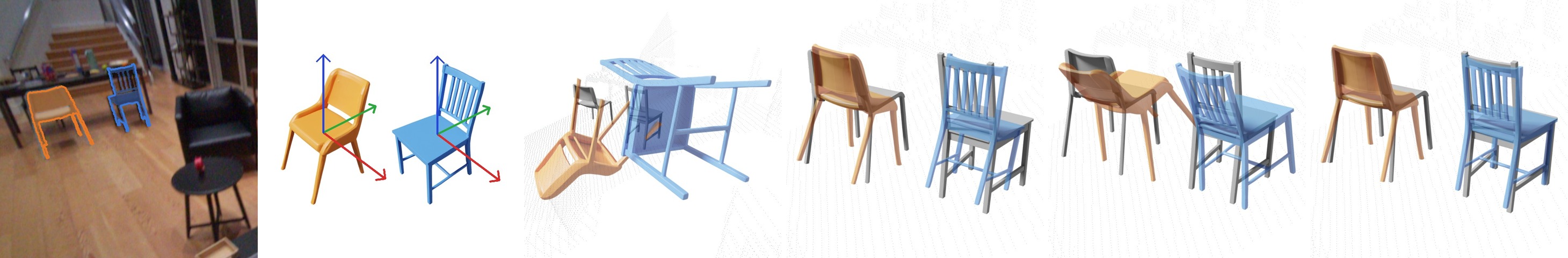}\\[3pt]
\caption{\textbf{CamTrace places generated objects close to their true pose, while the baselines tilt or flip them.}
All methods place the same SAM~3D mesh here, so columns differ only in pose. Grey: true mesh. Colour: placed mesh.
More examples are in \cref{sec:s:qual} and on the project page.}
\label{fig:qual_final}
\end{figure*}

%% file: sec/experiments/04_ablation.tex
\subsection{Ablation}
\label{sec:exp:ablation}

\input{tables/abl_design}

\Cref{tab:abl_variants} isolates three design choices (\cref{sec:method:readout}): mutual filtering, map pooling, and depth.
CamTrace-S replaces the depth constraint with silhouette agreement in RANSAC scoring and refinement.
All rows use the same meshes.

\paragraph{Mutual filtering and depth improve pose accuracy.}
\label{sec:exp:ablation:dual}
\label{sec:exp:ablation:depth}
Mutual filtering generally lowers rotation error (\cref{tab:abl_variants}).
Self-occluded voxels have no image patch of their own, so their links are noisy or point to attention sinks~\cite{xiao2024sinks,darcet2024registers} (\cref{sec:method:heads}).
The filter removes many of them, which likely leaves fewer noisy links for the camera fit.
With pooled mutual links, depth lowers the error further for both generators and datasets, possibly by separating poses with similar image projections.
We therefore use both by default.
However, even without depth, CamTrace-S remains competitive with GigaPose~\cite{gigapose}, the strongest depth-free pose estimator, with lower mean ICP-Rot in three of four comparisons.

\paragraph{Pooling maps for robustness.}
\label{sec:exp:ablation:method_variants}
With depth, the top-ranked map alone closely matches the 32-map pool (\cref{tab:abl_variants}).
However, we still pool the maps, because the label-free search reliably finds a group of accurate heads, but not necessarily the single best one (\cref{sec:s:search}).
In a pool, each of the top $M$ heads contributes, so their order barely matters.
As a result, one fixed pool of 8 heads at 4 flow steps stays close to the best setting for every tested generator (\cref{sec:s:pool}).

%% file: tables/abl_design.tex
\begin{table}[b]
\centering
\footnotesize
\setlength{\tabcolsep}{5pt}
\definecolor{oursBg}{HTML}{E3EAF6}
\begin{tabular}{@{}l cccc@{}}
\toprule
\textbf{CamTrace Ablation} & \multicolumn{2}{c}{SAM~3D meshes} & \multicolumn{2}{c}{Amodal3R meshes} \\
\cmidrule(lr){2-3} \cmidrule(l){4-5}
& SA-3DAO & ADT & SA-3DAO & ADT \\
\midrule
\multicolumn{5}{@{}l}{\textit{With depth: CamTrace}} \\
\quad SAM~3D pose output & 18.9\,{\scriptsize $\pm$1.1} & 11.4 & -- & -- \\
\quad 1 map, 3D$\to$2D & 20.2\,{\scriptsize $\pm$1.0} & 14.3 & 28.0\,{\scriptsize $\pm$1.0} & 25.7 \\
\quad 1 map, 3D$\leftrightarrow$2D & 17.3\,{\scriptsize $\pm$1.6} & 10.4 & 25.7\,{\scriptsize $\pm$2.2} & 20.9 \\
\rowcolor{oursBg}
\quad 32 maps, 3D$\leftrightarrow$2D & \textbf{17.0}\,{\scriptsize $\pm$0.6} & \textbf{10.3} & \textbf{25.6}\,{\scriptsize $\pm$1.9} & \textbf{20.1} \\
\midrule
\multicolumn{5}{@{}l}{\textit{Without depth: CamTrace-S (silhouette)}} \\
\quad GigaPose & 23.1\,{\scriptsize $\pm$1.9} & 15.9 & 28.9\,{\scriptsize $\pm$1.6} & \textbf{24.9} \\
\quad 1 map, 3D$\to$2D & 21.2\,{\scriptsize $\pm$2.0} & 16.1 & 28.6\,{\scriptsize $\pm$2.1} & 27.0 \\
\quad 1 map, 3D$\leftrightarrow$2D & 19.7\,{\scriptsize $\pm$1.2} & \textbf{15.2} & \textbf{26.6}\,{\scriptsize $\pm$0.6} & 25.7 \\
\quad 32 maps, 3D$\leftrightarrow$2D & \textbf{19.6}\,{\scriptsize $\pm$1.0} & 15.6 & \textbf{26.6}\,{\scriptsize $\pm$0.7} & 27.1 \\
\bottomrule
\end{tabular}
\caption{\textbf{Mutual filtering and depth each lower the rotation error.}
Mutual filtering removes many noisy links of self-occluded voxels, and depth separates poses with similar image projections.
Pooling 32 maps changes the error little, but makes the readout robust to the order of the head ranking (\cref{sec:exp:ablation:method_variants}).
ICP-Rot ($^\circ$), with $\pm$ the std over five seeds on SA-3DAO.
1 map: the top-ranked head at the first flow step. 32 maps: the top 8 heads at 4 flow steps.
3D$\to$2D: the attention peak of each voxel. 3D$\leftrightarrow$2D: mutual links only.}
\label{tab:abl_variants}
\end{table}

%% file: sec/experiments/05_limitations.tex
\subsection{Limitations}
\label{sec:exp:limits}

\input{sec/fig/limits_bars}

We briefly analyse the limitations of CamTrace, which concern specific degrees of freedom, occlusion, and the generator architectures it applies to.
We measure the first two on the 1{,}014 ADT instances that every method poses (\cref{fig:limits}).
We compare CamTrace with the SAM~3D pose output, and the depth-free CamTrace-S with GigaPose.
We split the ICP-Rot error (\cref{sec:exp:scene}) into rotations about the image $x$-axis (pitch), the image $y$-axis (yaw), and the viewing direction (roll).
We measure the shift of the object centre relative to the RMS radius of the ground-truth mesh.
Occlusion is the hidden share of the object's silhouette, from the visibility ratio of ADT.

\paragraph{Pitch and yaw are the hardest to recover.}
All methods have a larger error in pitch and yaw than in roll (\cref{fig:limits}).
Small pitch and yaw rotations likely change the image of an object less than an equal roll, so the image alone constrains them weakly.
Depth adds the missing cue: CamTrace and the SAM~3D pose output, which both use depth, have lower pitch and yaw errors than the two depth-free methods, and CamTrace has the lowest of all.
All methods also shift the object most along the viewing direction, which partly reflects their shared depth-based scale correction (\cref{sec:exp:scene}).

\paragraph{The most occluded objects are the hardest for every method.}
All methods have their largest error on the most occluded objects (\cref{fig:limits}).
CamTrace is the most accurate up to 20\% occlusion.
Its lead over the SAM~3D pose output narrows until the two are on par above 20\%, likely because fewer visible patches leave fewer correspondences.
Without depth, CamTrace-S matches or beats GigaPose at every level.

\paragraph{The readout needs latent tokens at fixed 3D positions.}
CamTrace projects each latent token through its 3D position, so it does not apply to generators with unordered latents, such as vector-set generators (\cref{sec:related}).

%% file: sec/fig/limits_bars.tex
\definecolor{lbGiga}{HTML}{A6A6A6}
\definecolor{lbPose}{HTML}{D9822B}
\definecolor{lbOurs}{HTML}{1F4E9C}
\definecolor{lbOursS}{HTML}{8FB8DE}
\newcommand{\limpanel}[5]{%
  \begin{scope}[xshift=#1cm]
    \foreach \t in {#3} {
      \draw[black!12, line width=0.3pt] (0,{\t/#2*1.9}) -- (2.25,{\t/#2*1.9});
      \node[left, inner sep=1.5pt, text=black!70] at (0,{\t/#2*1.9}) {\t};
    }
    \foreach \g/\lab/\a/\s/\b/\c in {#5} {
      \fill[lbGiga]  ({0.085+\g*0.75},0) rectangle ++(0.135,{\a/#2*1.9});
      \fill[lbOursS] ({0.230+\g*0.75},0) rectangle ++(0.135,{\s/#2*1.9});
      \fill[lbPose]  ({0.385+\g*0.75},0) rectangle ++(0.135,{\b/#2*1.9});
      \fill[lbOurs]  ({0.530+\g*0.75},0) rectangle ++(0.135,{\c/#2*1.9});
      \node[below, inner sep=2pt] at ({0.375+\g*0.75},0) {\lab};
    }
    \draw[black!60, line width=0.4pt] (0,0) -- (2.25,0);
    \node[above, inner sep=2pt] at (1.125,1.95) {#4};
  \end{scope}}

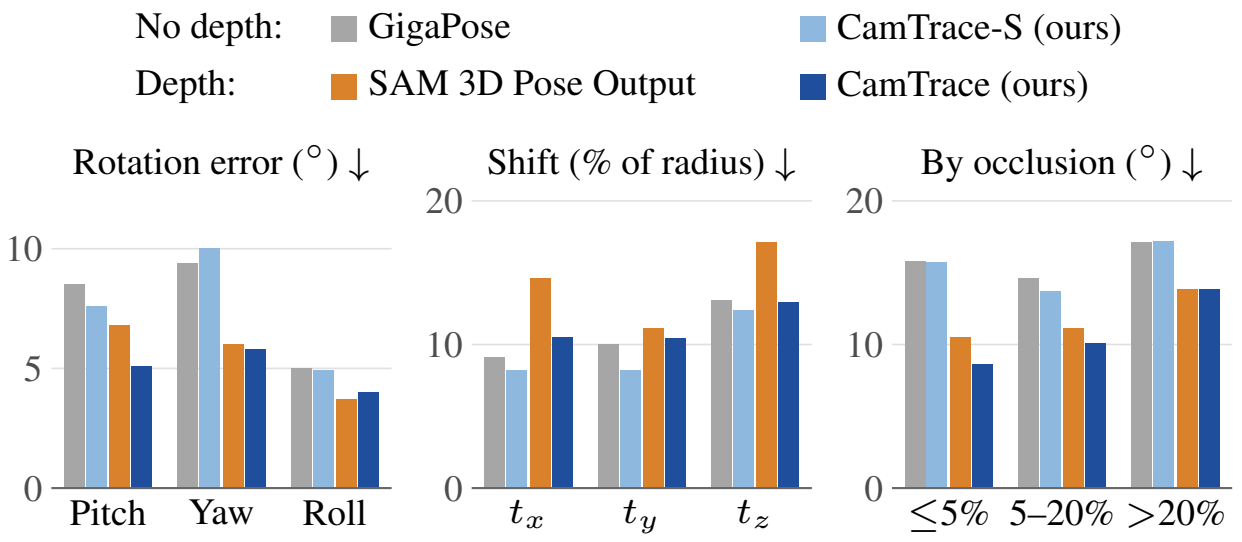
\begin{figure}[t]
\centering
\begin{tikzpicture}[font=\scriptsize]
  \limpanel{0}{12}{0,5,10}{Rotation error ($^\circ$) $\downarrow$}{0/Pitch/8.5/7.6/6.8/5.1, 1/Yaw/9.4/10.0/6.0/5.8, 2/Roll/5.0/4.9/3.7/4.0}
  \limpanel{2.78}{20}{0,10,20}{Shift (\% of radius) $\downarrow$}{0/$t_x$/9.1/8.2/14.6/10.5, 1/$t_y$/10.0/8.2/11.1/10.4, 2/$t_z$/13.1/12.4/17.1/12.9}
  \limpanel{5.56}{20}{0,10,20}{By occlusion ($^\circ$) $\downarrow$}{0/$\le$5\%/15.8/15.7/10.5/8.6, 1/5--20\%/14.6/13.7/11.1/10.1, 2/$>$20\%/17.1/17.2/13.8/13.8}
  \begin{scope}[shift={(0.85,2.95)}]
    \foreach \y/\lab in {0/No depth:, -0.38/Depth:} \node[right, inner sep=0pt] at (-0.3,{\y+0.085}) {\lab};
    \foreach \x/\y/\c/\lab in {1.0/0/lbGiga/GigaPose, 4.1/0/lbOursS/CamTrace-S (ours),
                               1.0/-0.38/lbPose/SAM~3D Pose Output, 4.1/-0.38/lbOurs/CamTrace (ours)} {
      \fill[\c] (\x,\y) rectangle ++(0.17,0.17);
      \node[right, inner sep=2pt] at ({\x+0.17},{\y+0.085}) {\lab};
    }
  \end{scope}
\end{tikzpicture}
\caption{\textbf{All methods are least accurate in pitch, yaw, and along the line of sight (ADT, SAM~3D meshes).}
Depth helps with pitch and yaw: CamTrace and the SAM~3D pose output, which both use depth, have lower pitch and yaw errors than the two depth-free methods, and CamTrace has the lowest of all.
CamTrace also has the lowest rotation error at every occlusion level, on par with the SAM~3D pose output above 20\%.}
\label{fig:limits}
\end{figure}

%% file: sec/6_conclusion.tex
\section{Conclusion}
\label{sec:conclusion}

Voxel-based image-to-3D generators produce each object in its own coordinate frame, which leaves its placement in the scene unresolved.
We show that the cross-attention of these generators implicitly encodes the correspondences needed for estimating the object's pose relative to the camera.
Because these correspondences agree with a single camera projection, a label-free search finds the heads that hold them, and CamTrace reads the camera from their correspondences during generation, without explicit pose or correspondence training.
The resulting poses beat those of dedicated pose estimators with every tested generator.
We hypothesise that the generator learns these correspondences because it must put each image detail on the right voxel.
Yet only a few heads hold them, possibly because the model learns to separate geometric from semantic information.
We leave the investigation of this phenomenon to future work.
While we focused our evaluation on 3D voxel tokens, it would be interesting to test whether generators with other positioned 3D tokens, such as Gaussians or points, hold the same correspondences.

%% file: appendix/sec/intro.tex
\providecommand{\suppldocname}{supplementary material}
\providecommand{\supplprefix}{S}  %
\noindent CamTrace is a training-free readout that recovers the camera pose of voxel-based image-to-3D generators from the 2D--3D correspondences that emerge in their cross-attention.
This \suppldocname{} gives additional qualitative and quantitative results showing the generality and robustness of CamTrace.
\Cref{sec:s:cupid} compares these emergent correspondences with those of CUPID~\cite{cupid}, a generator trained to predict 2D--3D correspondences.
Under the same CamTrace camera fit, the emergent correspondences of SAM~3D, Amodal3R, and Hi3DGen place objects more accurately than CUPID's supervised ones.
\Cref{sec:s:emergent} shows that such correspondences form in all five tested generators, on renders and on real photos, and that the label-free head search finds the heads that carry them.
\Cref{sec:s:ablation} shows that one fixed pool of attention maps works for all tested generators, as its exact size barely matters.
\Cref{sec:s:seeds} ranks the methods within each of the five generation seeds that \cref{tab:model_agnostic} averages.
Across the 50 combinations of generator, seed, and metric, CamTrace places objects best in 45 and is a close second in the other five.
\Cref{sec:s:qual} shows additional qualitative examples.
As in \cref{sec:exp:scene}, every method that uses depth, whether generator or pose estimator, receives the depth estimated by MoGe-2~\cite{moge2}.
Tables and figures without the prefix ``\supplprefix'' refer to the paper.

%% file: appendix/fig/sA_links_float.tex
\begin{figure*}[t]
\centering
\includegraphics[width=\textwidth]{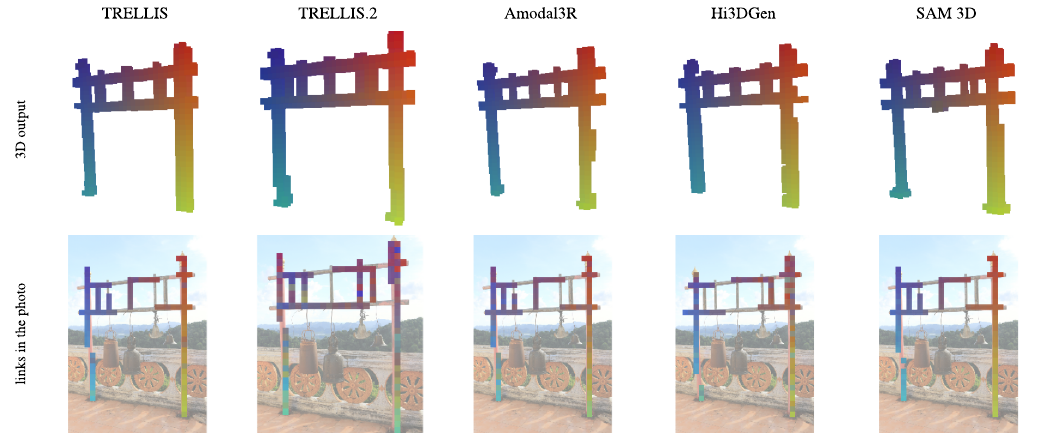}
\caption{\textbf{On a real image, every generator implicitly links image patches to the matching parts of its 3D output.}
Each voxel is coloured by where it appears in the image and by its depth (top), and each image patch takes the mean colour of the voxels that CamTrace links to it (bottom).
Where a patch has the colour of the object part it shows, its links are correct.
SA-3DAO example, seed 42.}
\label{fig:s:links}
\end{figure*}

%% file: appendix/sec/d_cupid.tex
\section{Emergent versus Supervised Correspondences: Comparison with CUPID}
\label{sec:s:cupid}

\begin{table}[t]
\centering
\footnotesize
\setlength{\tabcolsep}{2.5pt}
\newcommand{\dottedrule}{\noalign{\vskip 1.5pt\hbox to \linewidth{\leaders\hbox to 2pt{\hss\rule{0.6pt}{0.4pt}\hss}\hfill}\vskip 1.5pt}}
\newcolumntype{Y}{>{\centering\arraybackslash}X}
\begin{tabularx}{\linewidth}{@{}l c YY c YY@{}}
\toprule
& & \multicolumn{2}{c}{SA-3DAO} && \multicolumn{2}{c}{ADT} \\
\cmidrule{3-4} \cmidrule{6-7}
Generator & Correspondences & \shortstack{ADD-S\\@0.1$\uparrow$} & Rot$\downarrow$ &&
\shortstack{ADD-S\\@0.1$\uparrow$} & Rot$\downarrow$ \\
\midrule
\multicolumn{7}{@{}l}{\emph{CUPID as released (own solver, estimated $K$)}} \\
CUPID & supervised & 0.06 & 39.5 && 0.01 & 36.7 \\
\midrule
\multicolumn{7}{@{}l}{\emph{CamTrace fit (with depth)}} \\
CUPID & supervised & \underline{0.66} & 31.5 && 0.60 & 31.8 \\
\dottedrule
TRELLIS & emergent & 0.63 & 29.9 && 0.60 & 29.5 \\
TRELLIS.2 & emergent & 0.58 & 30.9 && 0.50 & 29.4 \\
Amodal3R & emergent & \underline{0.66} & 25.9 && \underline{0.81} & \underline{20.3} \\
Hi3DGen & emergent & \underline{0.66} & \underline{22.3} && 0.79 & 21.3 \\
SAM~3D & emergent & \textbf{0.78} & \textbf{16.9} && \textbf{0.94} & \textbf{10.4} \\
\midrule
\multicolumn{7}{@{}l}{\emph{CamTrace-S fit (object mask instead of depth)}} \\
CUPID & supervised & 0.61 & 33.2 && 0.52 & 35.7 \\
\dottedrule
TRELLIS & emergent & 0.53 & 39.1 && 0.42 & 39.3 \\
TRELLIS.2 & emergent & 0.53 & 31.9 && 0.36 & 39.1 \\
Amodal3R & emergent & \underline{0.69} & 27.3 && \underline{0.75} & \underline{27.4} \\
Hi3DGen & emergent & 0.66 & \underline{25.7} && 0.71 & \underline{27.4} \\
SAM~3D & emergent & \textbf{0.71} & \textbf{19.9} && \textbf{0.93} & \textbf{15.7} \\
\bottomrule
\end{tabularx}
\caption{\textbf{Emergent correspondences of SAM~3D, Amodal3R, and Hi3DGen place objects better than CUPID's supervised correspondences.}
This holds under both camera fits and on both datasets.
CUPID fine-tunes TRELLIS with explicit 2D--3D correspondence supervision.
The generators of all other rows were never trained to output correspondences.
Among the generators with emergent correspondences, only SAM~3D trains with pose labels, so strong correspondences emerge with and without pose supervision.
All rows except the first use the known intrinsics $K$.
Rot is the mean ICP-Rot in degrees. ICP-Rot and ADD-S@0.1 follow \cref{sec:exp:scene}.
All CamTrace and CamTrace-S rows are scored on the same objects.
Bold and underlining mark the best and second best within each fit.
Generation seed 42.}
\label{tab:s:cupid}
\end{table}

CUPID~\cite{cupid} fine-tunes TRELLIS with explicit 2D--3D correspondence supervision to predict the image coordinate of each voxel, and recovers the camera with its own solver, using an estimated field of view.
Its correspondences are learned explicitly (supervised), and they exist only for CUPID.
In contrast, CamTrace requires no training or correspondence supervision.
It reads the 2D--3D links that emerge in the cross-attention of a voxel-based generator, whether or not the generator saw pose labels, and fits one camera to these links (\cref{sec:method:readout}).
The two pipelines therefore differ both in where the correspondences come from and in how the camera is fitted.

\paragraph{Setup.}
We test CUPID in two ways on SA-3DAO and ADT, with generation seed 42.
First, we run CUPID as released, with its own solver and estimated field of view.
Second, we run the CamTrace fit on CUPID's supervised correspondences and on the emergent links of five other generators.
Every CamTrace fit takes the known intrinsics $K$, so all correspondences are fitted under the same conditions.
We test both CamTrace, which uses depth, and \mbox{CamTrace-S}, which uses the object mask in place of the depth.
Each method poses the mesh of its own generator, so mesh quality also enters the scores.
We therefore report this comparison separately from \cref{tab:model_agnostic}.

\paragraph{Explicitly trained vs.\ emergent correspondences on TRELLIS.}
As released, CUPID rarely places objects correctly on real photos (\cref{tab:s:cupid}).
Its estimated field of view is off by more than $30^\circ$ on average.
We therefore refit CUPID's correspondences with the CamTrace solvers, so that all correspondences share the same camera fit.

Since CUPID is a fine-tuned TRELLIS, comparing the two comes closest to isolating the effect of correspondence supervision.
Under CamTrace, the supervision brings no gain: both reach a similar ADD-S@0.1, and CUPID has a slightly worse ICP-Rot.
Under CamTrace-S, which uses the object mask instead of depth, CUPID is better on both metrics.
The supervision thus seems to resolve ambiguities in the emergent correspondences that depth already resolves under CamTrace.
TRELLIS and TRELLIS.2 fall behind CUPID in ADD-S@0.1 in most settings, consistent with their weak emergent correspondences on real photos (\cref{sec:s:links}).
However, weaker correspondences do not make CamTrace weaker than the baselines: with TRELLIS and TRELLIS.2, it still places objects better than every external pose estimator in the five-seed average on SA-3DAO (\cref{tab:model_agnostic}).

\paragraph{Emergent correspondences of SAM~3D, Amodal3R, and Hi3DGen place objects better than CUPID's supervised correspondences.}
Under the same CamTrace fit, the emergent links of Amodal3R, Hi3DGen, and SAM~3D outperform CUPID's supervised correspondences (\cref{tab:s:cupid}).
They give a lower ICP-Rot and an equal or higher ADD-S@0.1 with both CamTrace and CamTrace-S.
None of these three generators was trained to output correspondences, whereas CUPID learns its correspondences from explicit 2D--3D correspondence supervision.
Switching from TRELLIS to Amodal3R, Hi3DGen, or SAM~3D lowers ICP-Rot far more than fine-tuning TRELLIS into CUPID.
Under CamTrace, the switch lowers ICP-Rot by $4^\circ$ to $19^\circ$, whereas fine-tuning raises it by up to $2^\circ$.
Under CamTrace-S, the switch lowers ICP-Rot by $12^\circ$ to $24^\circ$, whereas fine-tuning lowers it by at most $6^\circ$.
The switch also improves ADD-S@0.1 at least as much as fine-tuning does.
Taken together, these results suggest that the quality of the emergent correspondences depends on the generator, and that the choice of generator matters more than correspondence supervision.
With a strong released generator, the training-free readout therefore places objects better than CUPID, without any fine-tuning.

\paragraph{Emergent correspondences are more practical.}
CUPID fine-tunes TRELLIS on synthetic renders, where 2D--3D correspondences are available by construction. Adapting this approach to another generator requires a new fine-tuning run, and training directly on real scenes would require collecting correspondence labels. CamTrace instead keeps the generator's weights frozen and only reads the emergent correspondences from its attention maps, so it needs neither correspondence labels nor fine-tuning.

%% file: appendix/sec/a_emergent.tex
\section{2D--3D Correspondences Emerge in Every Tested Generator}
\label{sec:s:emergent}
\Cref{sec:exp:corr} shows on SAM~3D~\cite{sam3d} as a representative example that some cross-attention heads link generated voxels to the image patches they project onto, and that the label-free search finds these heads (\cref{fig:screen}).
CamTrace recovers the camera pose from these 2D--3D correspondences with a PnP-RANSAC-based solver. It beats the strongest baseline on SA-3DAO~\cite{sam3d} with all five tested generators and on Aria Digital Twin (ADT)~\cite{adt} with both evaluated generators (\cref{tab:model_agnostic,tab:sam3d_only}).
Since an accurate pose requires correct correspondences, these results already suggest that correspondences emerge in every generator.
This section shows them directly for all tested generators, adding TRELLIS~\cite{trellis}, TRELLIS.2~\cite{trellis2}, Amodal3R~\cite{amodal3r}, and Hi3DGen~\cite{hi3dgen} to SAM~3D, and verifies that the label-free search finds heads in each of them that are nearly as accurate as those ranked with true poses (\cref{sec:s:search}).

\ifdefined\linksfloatplaced\else\input{appendix/fig/sA_links_float}\fi

\subsection{All Tested Generators Form Correspondences}
\label{sec:s:links}
\label{sec:s:domain}

\paragraph{Setup.}
All tested generators use cross-attention from voxels at fixed 3D positions to image patches.
CamTrace extracts 2D--3D correspondences from the attention maps of \emph{camera heads}, the cross-attention heads that best encode the camera pose.
We select these heads without labels (\cref{sec:method:heads}) and verify the selection with pose labels in \cref{sec:s:search}.
Beyond this shared design, the generators differ mainly in training data and supervision (\cref{tab:s:gens}), and some take extra inputs.
SAM~3D trains on real photos with pose labels and sees occluded objects, while Amodal3R also sees occluded objects but has no pose labels.
TRELLIS, TRELLIS.2, and Hi3DGen train on single-object renders without pose labels.
Besides the image, SAM~3D also takes a point map, Amodal3R an occlusion mask, and Hi3DGen a normal map.
We evaluate all generators on 240 object-centric Toys4K~\cite{toys4k} renders and on the 87 held-out ADT photos of real scenes from \cref{sec:exp:corr}.
As in \cref{sec:exp:scene}, we score only images with a valid output from every generator, which excludes none of the Toys4K renders and one of the 87 ADT photos.

\paragraph{Metric.}
Each correspondence, which we call a \emph{link}, pairs a voxel with the image patch that its attention selects.
As in CamTrace, we use the mutual links of its 32 attention maps (8 heads at 4 flow steps, \cref{sec:method:readout}), which pass the mutual nearest-neighbour check of \cref{eq:mutual}.
To verify and evaluate a link, we need the true projection of its voxel, but the generated shape lies in its own coordinate frame.
We therefore first align the shape to the ground-truth mesh with ICP, initialised with the most accurate camera fitted to a single attention map.
Choosing this camera uses the true pose, which serves only the evaluation and never CamTrace.
A link is correct if the aligned voxel, projected with the ground-truth camera, falls within 1.5 patch widths of its patch, the same inlier threshold we use in PnP-RANSAC.
We report the fraction of correct links and compare it with chance, which we obtain by replacing each matched patch with a random patch inside the object mask.
For shape quality, we scale the generated and ground-truth meshes to a common size, align them with global registration and ICP, and report the F-score at a distance threshold of 0.02.
Because this alignment removes the pose, the F-score reflects the shape alone and not the pose.
For pose, we report mean ICP-Rot and ADD-S@0.1 as defined in \cref{sec:exp:scene}.

\begin{table*}[t]
\centering
\footnotesize
\setlength{\tabcolsep}{3pt}
\input{appendix/tables/sA_gens}
\caption{\textbf{Every generator forms 2D--3D correspondences for pose estimation across both real and synthetic datasets.}
SAM~3D, the only generator trained on real photos, has the smallest synthetic-to-real gap.
A link is correct if its voxel projects within 1.5 patch widths of its patch.
Random patches inside the object mask would give only 1--2\% correct links.
Toys4K renders single objects like the training data of most generators, while ADT shows cluttered real scenes.
Only images with a valid output from every generator are scored.}
\label{tab:s:gens}
\end{table*}

\begin{table}[t]
\centering
\footnotesize
\setlength{\tabcolsep}{2pt}
\input{appendix/tables/sA_screen}
\caption{\textbf{Without pose labels, the search selects heads nearly as accurate as those ranked with true poses.}
Acc.@15$^\circ$ is the share of images on which the camera of a single head has an ICP-Rot below $15^\circ$, always measured with true poses.
The median head is taken over all cross-attention heads without any ranking, so it shows how far the selected heads rise above a typical head.
Blue marks the heads CamTrace uses.
T4K is Toys4K.}
\label{tab:s:screen}
\end{table}

\paragraph{Correspondences emerge in every generator, on renders and on real photos.}
On Toys4K, 30--43\% of links are correct, which is 16--23 times chance (\cref{tab:s:gens}).
ADT is harder, because its real photos contain clutter and occlusion.
There, 5--19\% of links are correct, with SAM~3D at the upper end, and every generator still scores 4--13 times chance.
Correspondences thus emerge in all tested generators and persist on real photos.
\Cref{fig:s:links} shows these correspondences on a real SA-3DAO photo, where each image patch takes the position colour of the voxels linked to it.

\paragraph{Cluttered real photos degrade every generator, and SAM~3D the least.}
On Toys4K, all tested generators recover the pose well, with a mean ICP-Rot of at most $6.8^\circ$ (\cref{tab:s:gens}).
On ADT, the four generators trained only on renders lose quality in shape, links, and pose, and their mean ICP-Rot rises to $24.9^\circ$--$29.6^\circ$.
SAM~3D degrades least and keeps a mean ICP-Rot of $9.7^\circ$.
Amodal3R and Hi3DGen fall between SAM~3D and the two TRELLIS models in shape, links, and ADD-S@0.1, although neither trains with supervised correspondences or pose labels.
Both likely benefit from cues beyond the RGB image: Amodal3R trains on occluded objects and takes an occlusion mask, which prepares it for the occlusion in ADT, and Hi3DGen takes a normal map, which carries the geometry of the object without its texture.
Since image domain, clutter, and occlusion change together between the two datasets, and the generators also differ in their inputs, this comparison cannot separate their effects.
Even on real scenes, however, CamTrace beats the strongest baseline with every generator, whether that baseline is an external pose estimator or the generator's own pose output (\cref{tab:model_agnostic,tab:sam3d_only}).

\subsection{Camera Attention Heads Can Be Selected Without Pose Labels}
\label{sec:s:search}

\Cref{sec:s:links} shows that correspondences emerge in all tested generators.
CamTrace reads them from the camera heads that the label-free search selects (\cref{sec:method:heads}).
\Cref{sec:exp:corr} validates this search on SAM~3D as a representative example, and we now validate it on all tested generators.

\paragraph{Setup.}
To evaluate each head on its own, we fit a camera pose for each image from that head's correspondences alone, using EPnP~\cite{epnp} inside RANSAC~\cite{ransac}, the same fit as the head score (\cref{sec:method:heads}).
Unlike CamTrace and CamTrace-S, this fit uses neither depth nor the silhouette and does not pool several heads, so it measures what the correspondences of a single head carry, and its accuracy is lower than that of the full readout.
We place the generated shape with this pose and measure ICP-Rot against the ground truth (\cref{sec:exp:scene}).
A head's accuracy is its acc.@15$^\circ$, the fraction of images with ICP-Rot below $15^\circ$.
We then compare two selections: the eight heads with the highest label-free scores, which CamTrace uses, and the eight heads with the highest measured accuracy, which require pose labels.
We also compute Pearson's $r$ between label-free score and acc.@15$^\circ$ over all heads.
As a reference that involves no ranking, we also report the median acc.@15$^\circ$ over all cross-attention heads of the generator, which describes a typical head (median head).
We run this comparison on 60 further held-out Toys4K~\cite{toys4k} renders and on the 87 held-out ADT~\cite{adt} photos of \cref{sec:exp:corr}.
Toys4K resembles the training renders of TRELLIS, TRELLIS.2, Amodal3R, and Hi3DGen, while ADT shows real scenes, so the two sets test the search under a small and a large domain shift.

\begin{figure*}[t]
\centering
\includegraphics[width=\textwidth]{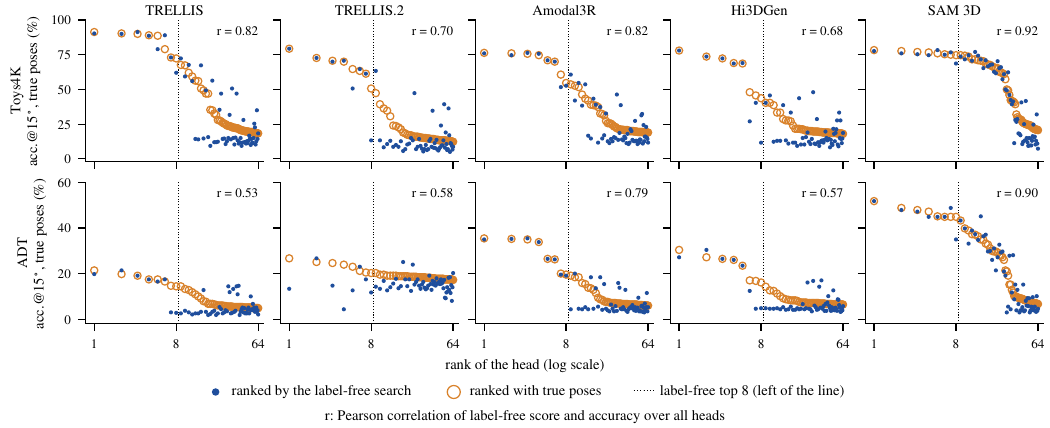}
\caption{\textbf{The label-free ranking selects attention heads nearly as accurate as those ranked with true poses.}
Each head appears once in each ranking, so where the blue dots follow the orange ones, both rankings place equally accurate heads at the same rank.
Left of the dotted line, the label-free top 8 used by CamTrace reach almost the accuracy of the top 8 ranked with true poses (\cref{tab:s:screen}).
Only ranks 1 to 64 are shown, because the remaining heads carry little camera information.}
\label{fig:s:screen}
\end{figure*}

\paragraph{Cross-attention heads selected without labels are nearly as accurate as heads selected with labels.}
For all tested generators and on both datasets, the heads selected without labels come within 8 percentage points of the acc.@15$^\circ$ of the heads selected with pose labels (\cref{tab:s:screen}).
Toys4K renders resemble the training data distribution of most generators, and there the label-free search nearly matches the ranking with true poses.
Its top 8 heads reach an acc.@15$^\circ$ of 55--83\%, at most 2 percentage points below the top 8 ranked with true poses for SAM~3D, TRELLIS, and Amodal3R, and at most 7 percentage points below for TRELLIS.2 and Hi3DGen.
The median acc.@15$^\circ$ over all cross-attention heads, which involves no ranking, is only 9--16\%, showing that only a few heads encode the camera well, and that the label-free search finds them.
The agreement also holds beyond the top 8: across all cross-attention heads of a generator, a higher label-free score predicts a higher pose accuracy, with Pearson's $r$ of 0.68--0.92 (\cref{fig:s:screen}).
On ADT, the shift from training to test images lowers the accuracy of both rankings: the label-free top 8 reach 15--46\% and the top 8 ranked with true poses 18--47\%.
The drop of the label-free top 8 is largest for TRELLIS (83\% to 15\%) and TRELLIS.2 (60\% to 15\%), the two generators that also lose the most correct links on real photos (\cref{sec:s:links}).
However, the label-free top 8 stay within 8 percentage points of the top 8 ranked with true poses, and Pearson's $r$ stays at 0.53--0.90, at least 0.79 for SAM~3D and Amodal3R, the two generators that train on occluded objects, which may explain their smaller shift on the cluttered ADT scenes.
On ADT, the median acc.@15$^\circ$ over all heads of TRELLIS.2 is 14\%, against 4--5\% for the other generators, so TRELLIS.2 spreads its camera information over many heads instead of concentrating it in a few (\cref{tab:s:screen}).
With TRELLIS.2 on SA-3DAO, CamTrace still places objects better than every pose estimator in the five-seed average (\cref{tab:model_agnostic}).
Overall, the domain shift weakens the generation and the camera heads, but barely the search: even on real scenes, the label-free search finds heads that are nearly as accurate as those ranked with true poses, without using a single pose label.

\paragraph{Correspondences that start at image patches are more often correct.}
Each cross-attention map relates voxels to image patches, so a link can be read in two directions (\cref{eq:link}).
A 3D$\to$2D link starts at a voxel and pairs it with the patch that this voxel attends to most.
Every voxel then receives a link, including the voxels that the shape hides from the camera.
A 2D$\to$3D link starts at a patch and pairs it with the voxel that attends most to this patch.
Since each patch shows only the visible surface of the object, this direction should mostly select visible voxels.
The choice of direction matters for the head search of \cref{sec:method:heads}, which scores each head by the inlier fraction of a camera fitted to its links.
Hidden voxels rarely link to the correct patch, so their links lower this score even for heads that encode the camera well.
To compare the two directions, we run SAM~3D on the 87 held-out ADT photos and project its voxels with the true camera, as in \cref{sec:s:links}.
A voxel counts as hidden if the generated shape blocks its ray to the camera.
A link counts as correct if its patch lies within 1.5 patch widths of the projected voxel.
We average the share of visible and of correct links over the 32 attention maps of CamTrace and over all photos.
As expected, 74.8\% of the 2D$\to$3D links fall on visible voxels, against 52.5\% of the 3D$\to$2D links.
The 2D$\to$3D links are also more often correct, at 21.0\% against 12.6\%.
This gain does not come from visibility alone, because even on visible voxels 23.0\% of the 2D$\to$3D links are correct, against 15.7\% of the 3D$\to$2D links.
The inlier fraction of 2D$\to$3D links therefore reflects the camera information of a head more directly, which is why the head search reads links in this direction.

%% file: appendix/tables/sA_gens.tex
\begin{tabular*}{\textwidth}{@{\extracolsep{\fill}}l ccc cc cc cc cc@{}}
\toprule
& \multicolumn{3}{c}{Training on} & \multicolumn{2}{c}{Shape: F-score$\uparrow$} & \multicolumn{2}{c}{Correct links (\%)$\uparrow$} & \multicolumn{2}{c}{ICP-Rot ($^\circ$)$\downarrow$} & \multicolumn{2}{c}{ADD-S@0.1$\uparrow$} \\
\cmidrule(lr){2-4} \cmidrule(lr){5-6} \cmidrule(lr){7-8} \cmidrule(lr){9-10} \cmidrule(l){11-12}
Generator & real photos & pose labels & occlusion & Toys4K & ADT & Toys4K & ADT & Toys4K & ADT & Toys4K & ADT \\
\midrule
TRELLIS~\cite{trellis} & no & no & no & 0.83 & 0.48 & 43 & 6 & 5.0 & 29.6 & 1.00 & 0.51 \\
TRELLIS.2~\cite{trellis2} & no & no & no & 0.85 & 0.43 & 33 & 5 & 5.2 & 27.4 & 1.00 & 0.52 \\
Amodal3R~\cite{amodal3r} & no & no & \cellcolor{black!10}\textbf{yes} & 0.71 & 0.54 & 30 & 10 & 6.8 & 24.9 & 1.00 & 0.74 \\
Hi3DGen~\cite{hi3dgen} & no & no & no & 0.76 & 0.52 & 33 & 10 & 6.0 & 28.9 & 1.00 & 0.70 \\
SAM~3D~\cite{sam3d} & \cellcolor{black!10}\textbf{yes} & \cellcolor{black!10}\textbf{yes} & \cellcolor{black!10}\textbf{yes} & 0.77 & 0.71 & 40 & 19 & 6.0 & 9.7 & 1.00 & 0.97 \\
\bottomrule
\end{tabular*}

%% file: appendix/tables/sA_screen.tex
\definecolor{oursBg}{HTML}{E3EAF6}
\begin{tabular*}{\columnwidth}{@{\extracolsep{\fill}}l cc cc cc@{}}
\toprule
& \multicolumn{6}{c}{acc.@15$^\circ$} \\
\cmidrule(l){2-7}
& \multicolumn{2}{c}{\cellcolor{oursBg}\shortstack{top 8\\label-free}} & \multicolumn{2}{c}{\shortstack{top 8\\true poses}} & \multicolumn{2}{c}{\shortstack{median\\head}} \\
\cmidrule(lr){2-3} \cmidrule(lr){4-5} \cmidrule(l){6-7}
Generator & \cellcolor{oursBg}T4K & \cellcolor{oursBg}ADT & T4K & ADT & T4K & ADT \\
\midrule
TRELLIS & \cellcolor{oursBg}83\% & \cellcolor{oursBg}15\% & 84\% & 18\% & 15\% & 4\% \\
TRELLIS.2 & \cellcolor{oursBg}60\% & \cellcolor{oursBg}15\% & 67\% & 23\% & 9\% & 14\% \\
Amodal3R & \cellcolor{oursBg}69\% & \cellcolor{oursBg}29\% & 70\% & 29\% & 16\% & 5\% \\
Hi3DGen & \cellcolor{oursBg}55\% & \cellcolor{oursBg}19\% & 62\% & 23\% & 15\% & 5\% \\
SAM~3D & \cellcolor{oursBg}75\% & \cellcolor{oursBg}46\% & 76\% & 47\% & 15\% & 5\% \\
\bottomrule
\end{tabular*}

%% file: appendix/sec/b_ablation.tex
\section{CamTrace Is Robust to the Number of Attention Maps Used}
\label{sec:s:ablation}
\label{sec:s:pool}
CamTrace fits the camera to correspondences pooled from several attention maps, because a single map may miss parts of the object that other maps link correctly (\cref{sec:method:readout}).
Pooling also makes the readout less sensitive to the order at the top of the label-free ranking, which finds accurate heads but does not always place the most accurate one first.
In a pool, every accurate head contributes, which is especially useful for generators such as TRELLIS.2, which spread their camera information over many heads instead of concentrating it in a few (\cref{sec:s:search}).
CamTrace uses one setting for every generator, the top $M=8$ heads at $N=4$ flow steps.
To test whether this choice matters, we vary the number of heads and the number of steps one at a time on the 87 held-out ADT photos of \cref{sec:exp:corr,sec:s:search}.

\ifdefined\sizefloatlater\else\input{appendix/fig/sB_size_float}\fi

\paragraph{Results.}
Between 2 and 16 heads and between 2 and 8 steps, mean ICP-Rot changes little and in no consistent direction across generators (\cref{fig:s:size}).
The shared $8 \times 4$ setting is not the minimum of every curve, as expected for a setting that was never tuned to a generator, yet it stays close to the minimum for every tested generator.
It is therefore a safe default rather than a tuned optimum, and one fixed pool reads the camera of every generator we tested.
The same pool carries over to SA-3DAO, where CamTrace beats every pose estimator in both ICP-Rot and ADD-S@0.1 for all tested generators in the five-seed average (\cref{tab:model_agnostic}).

%% file: appendix/fig/sB_size_float.tex
\begin{figure}[t]
\centering
\includegraphics[width=\columnwidth]{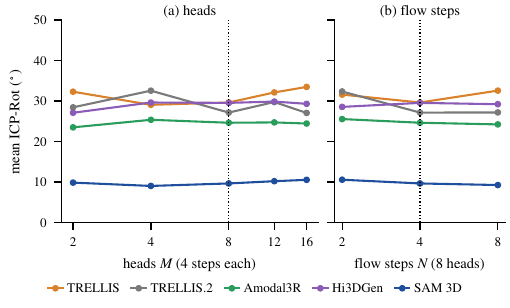}
\caption{\textbf{No generator depends on the exact pool size.}
Mean ICP-Rot of CamTrace on the 87 held-out ADT photos, with heads taken from the label-free ranking (\cref{fig:s:screen}).
Every curve stays nearly flat, so adding or removing heads or flow steps barely changes the accuracy.
The dotted lines mark the shared setting of eight heads and four flow steps, which stays close to the best value of every curve without being tuned to any generator.
Hi3DGen has only five steps in the first half of the flow, so its value at eight steps uses all five.}
\label{fig:s:size}
\end{figure}

%% file: appendix/sec/seeds.tex
\section{Pose Estimation Robustness Across Generation Seeds}
\label{sec:s:seeds}

\begin{figure}[t]
\centering
\includegraphics[width=\columnwidth]{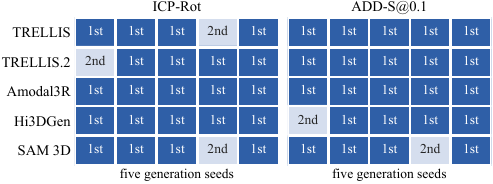}
\caption{\textbf{CamTrace ranks first in 45 of 50 single-seed comparisons.}
Rank of CamTrace on SA-3DAO for each generator, generation seed, and metric.
CamTrace competes with the four pose estimators and, for SAM~3D, also with its pose output.
Equal scores share the better rank.
CamTrace never ranks below second.}
\label{fig:s:seeds}
\end{figure}

\paragraph{Setup.}
The generation seed determines the initial noise of the flow, so the same image can yield different meshes for external pose estimators to register and different cross-attention correspondences for CamTrace's camera fit.
\Cref{tab:model_agnostic} therefore averages over five seeds.
Each generator runs on the same 90 SA-3DAO inputs~\cite{sam3d} with every seed, and every pose method poses each generation.
For each generator and seed, we compare methods on the same objects by excluding invalid meshes and any object for which a method lacks a valid score.
The evaluated subset therefore varies across seeds, between 78 and 87 objects for TRELLIS.2 and between 88 and 90 for the other generators.

\paragraph{CamTrace places objects best across all seeds.}
In each seed, all methods pose the same generations, so we can rank them seed by seed.
Against the four pose estimators and the SAM~3D pose output, CamTrace ranks first in 45 of the 50 comparisons (five generators, five seeds, two metrics), one of them tied in ADD-S@0.1 (\cref{fig:s:seeds}).
In the other five, it is a close second.
Its consistent advantage over external pose estimators may come from reusing correspondences formed during generation. When the generated mesh differs from the object in the image, those correspondences can still provide cues for placement that are difficult to recover by registering the generated mesh.
CamTrace also improves on SAM~3D's trained pose output on the same generations, on both metrics in four of the five seeds. One possible explanation is that fitting a camera to the voxel--patch correspondences explicitly enforces agreement with the input image, which can yield a more accurate pose than predicting it directly.

%% file: appendix/sec/c_qual.tex
\section{Additional Qualitative Examples Across Image-to-3D Generators}
\label{sec:s:qual}
\Cref{fig:s:scene} first shows a full ADT scene, in which each method places all nine objects generated from one photo. With both SAM~3D and Amodal3R meshes, CamTrace has the lowest mean ICP-Rot.
\Cref{fig:s:qual_trellis,fig:s:qual_trellis2,fig:s:qual_amodal3r,fig:s:qual_hi3dgen,fig:s:qual_sam3d} then compare CamTrace with the four pose estimators and, for SAM~3D, with the SAM~3D pose output, one generator per figure. \Cref{fig:s:qual_gens} finally shows how CamTrace places the outputs of all five tested generators. All six figures use the same four images, three from SA-3DAO and one from ADT.
The project page (\url{https://oscarbreiner.github.io/camtrace/}) shows these placements and more scenes in 3D, so each method can be inspected from any view.

%% file: appendix/sec/c_qual_figs.tex
\input{appendix/fig/sC_scene_float}

\begin{figure*}[p]
\centering
\includegraphics[width=0.8568\textwidth,height=0.93\textheight,keepaspectratio]{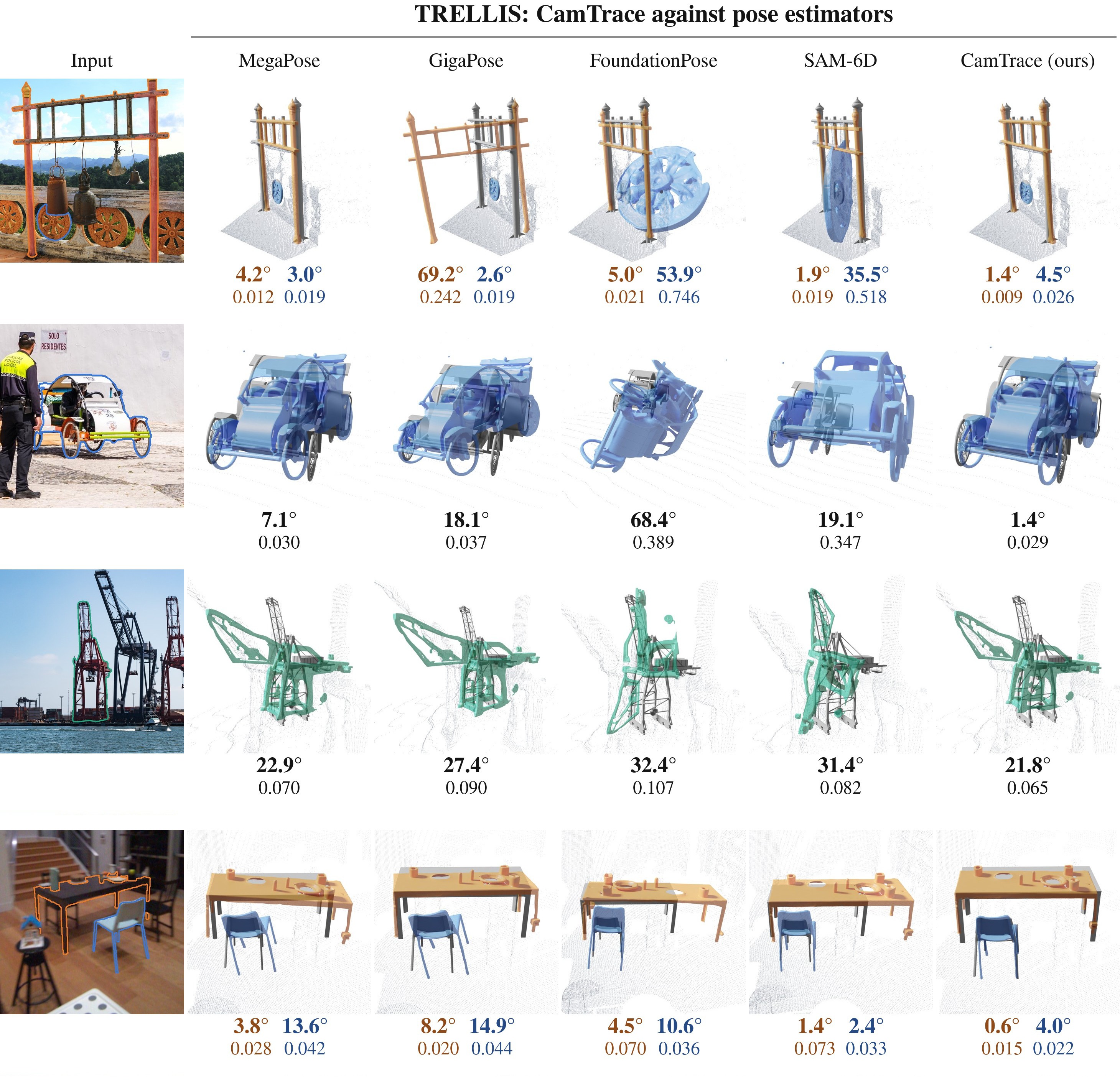}
\caption{\textbf{CamTrace against pose estimators on TRELLIS meshes.} MegaPose~\cite{megapose}, GigaPose~\cite{gigapose}, FoundationPose~\cite{foundationpose}, SAM-6D~\cite{sam6d}, and CamTrace place the same TRELLIS~\cite{trellis} mesh, so columns differ only in pose. Grey: true mesh. Colour: placed mesh. Numbers: ICP-Rot (top) and ADD-S (bottom) for each object. Top three rows: SA-3DAO. Bottom row: ADT.}
\label{fig:s:qual_trellis}
\end{figure*}

\begin{figure*}[p]
\centering
\includegraphics[width=0.8568\textwidth,height=0.93\textheight,keepaspectratio]{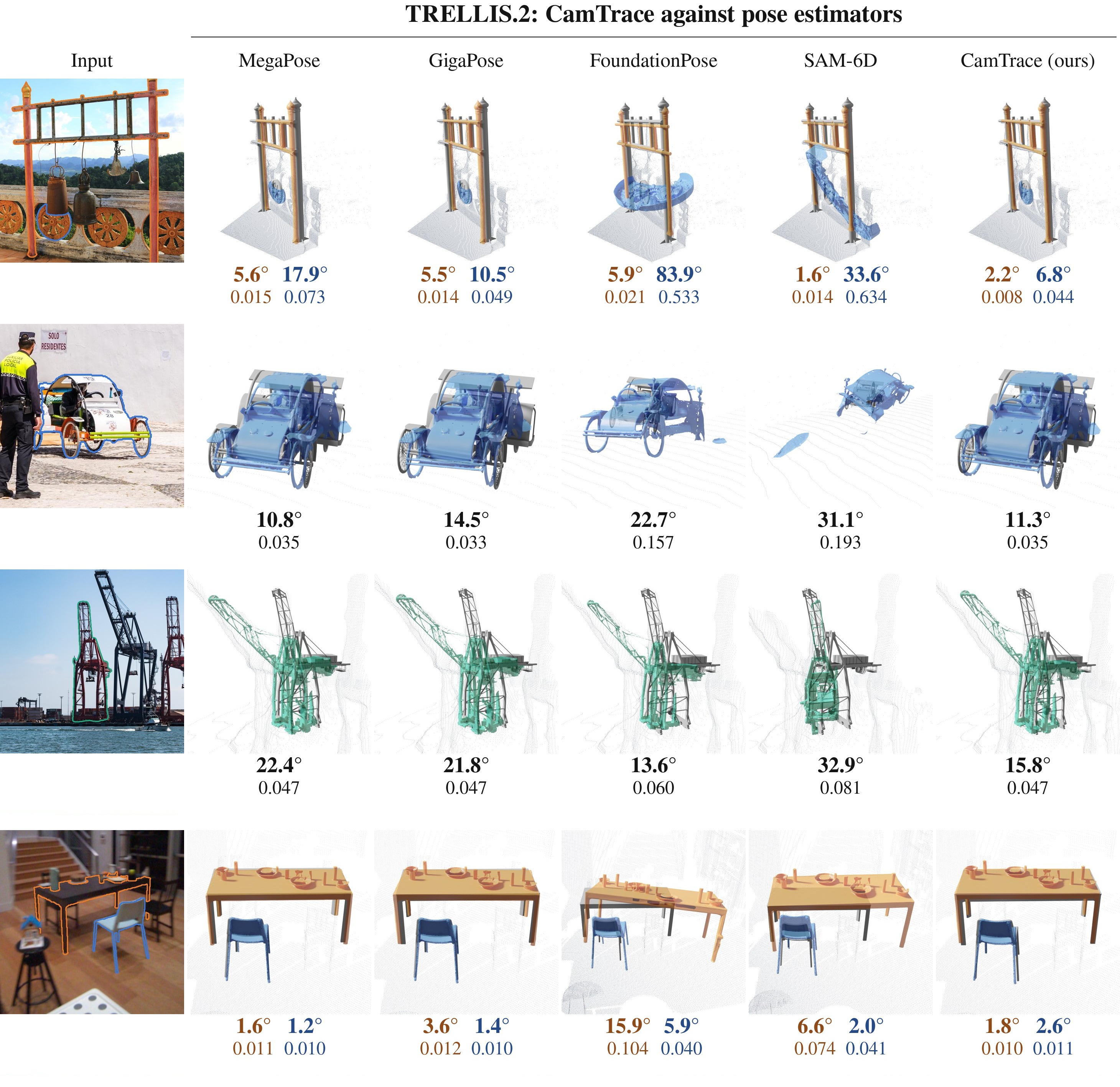}
\caption{\textbf{CamTrace against pose estimators on TRELLIS.2 meshes.} MegaPose~\cite{megapose}, GigaPose~\cite{gigapose}, FoundationPose~\cite{foundationpose}, SAM-6D~\cite{sam6d}, and CamTrace place the same TRELLIS.2~\cite{trellis2} mesh, so columns differ only in pose. Grey: true mesh. Colour: placed mesh. Numbers: ICP-Rot (top) and ADD-S (bottom) for each object. Top three rows: SA-3DAO. Bottom row: ADT.}
\label{fig:s:qual_trellis2}
\end{figure*}

\begin{figure*}[p]
\centering
\includegraphics[width=0.8568\textwidth,height=0.93\textheight,keepaspectratio]{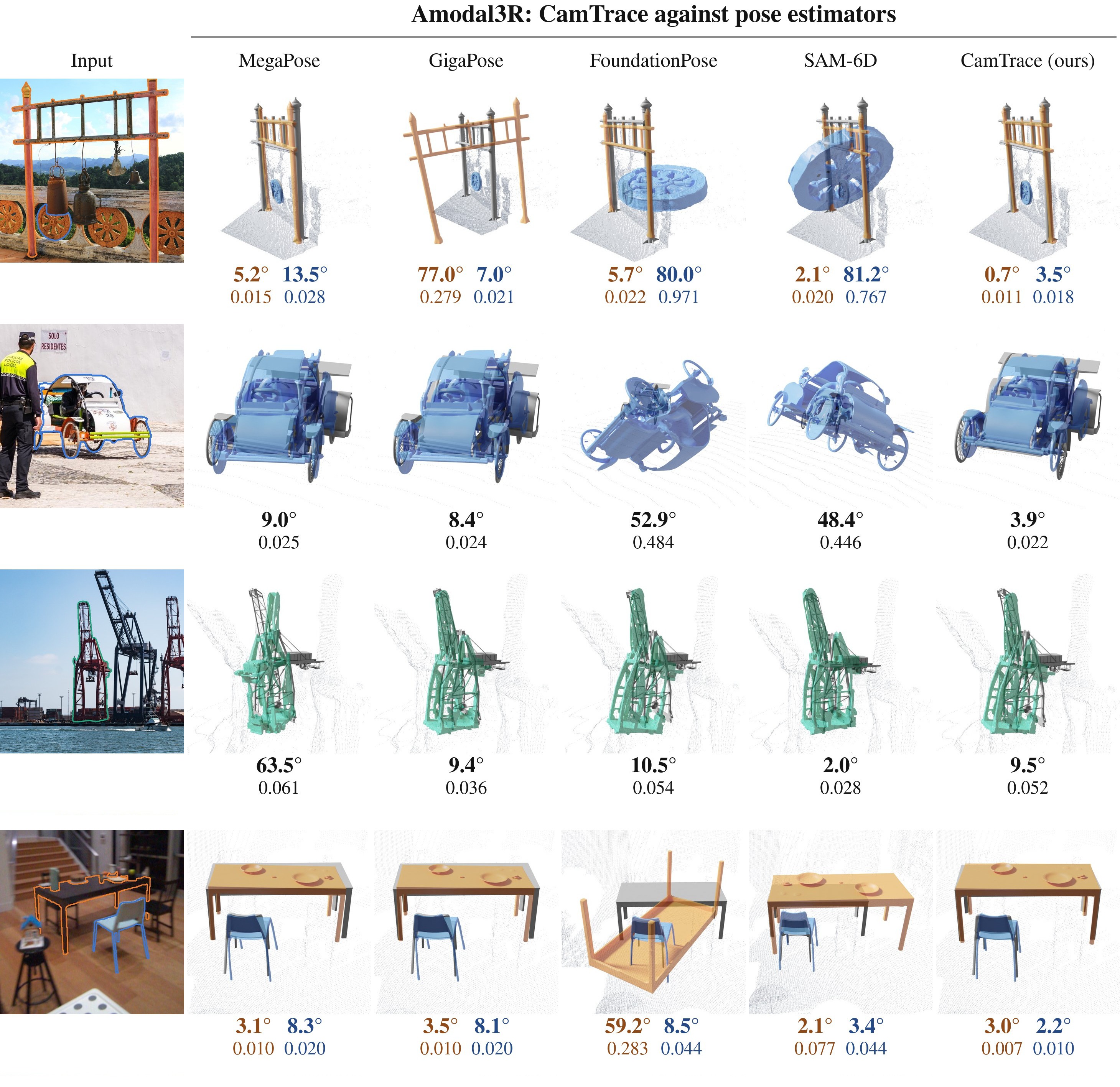}
\caption{\textbf{CamTrace against pose estimators on Amodal3R meshes.} MegaPose~\cite{megapose}, GigaPose~\cite{gigapose}, FoundationPose~\cite{foundationpose}, SAM-6D~\cite{sam6d}, and CamTrace place the same Amodal3R~\cite{amodal3r} mesh, so columns differ only in pose. Grey: true mesh. Colour: placed mesh. Numbers: ICP-Rot (top) and ADD-S (bottom) for each object. Top three rows: SA-3DAO. Bottom row: ADT.}
\label{fig:s:qual_amodal3r}
\end{figure*}

\begin{figure*}[p]
\centering
\includegraphics[width=0.8568\textwidth,height=0.93\textheight,keepaspectratio]{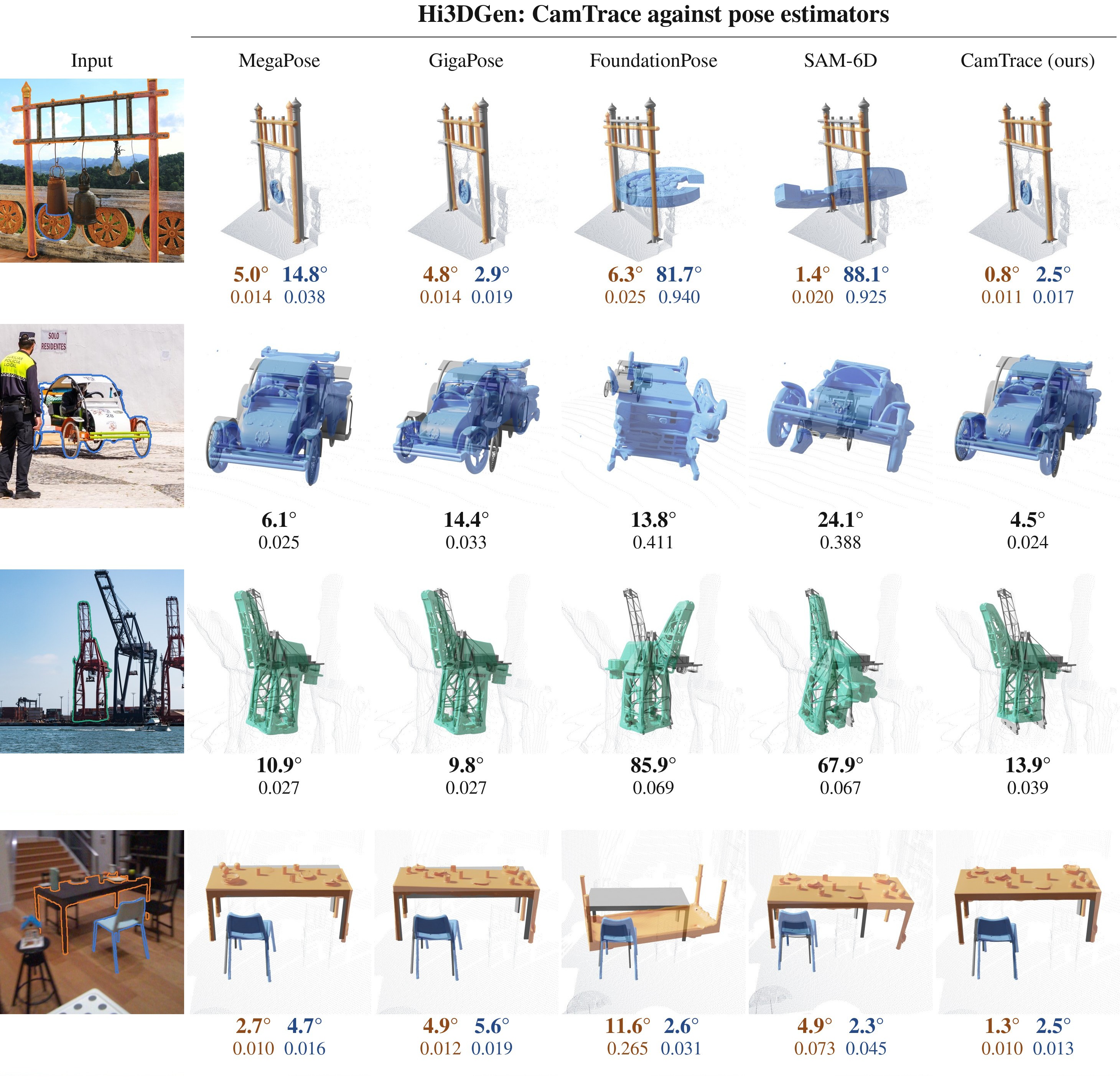}
\caption{\textbf{CamTrace against pose estimators on Hi3DGen meshes.} MegaPose~\cite{megapose}, GigaPose~\cite{gigapose}, FoundationPose~\cite{foundationpose}, SAM-6D~\cite{sam6d}, and CamTrace place the same Hi3DGen~\cite{hi3dgen} mesh, so columns differ only in pose. Grey: true mesh. Colour: placed mesh. Numbers: ICP-Rot (top) and ADD-S (bottom) for each object. Top three rows: SA-3DAO. Bottom row: ADT.}
\label{fig:s:qual_hi3dgen}
\end{figure*}

\begin{figure*}[p]
\centering
\includegraphics[width=\textwidth,height=0.93\textheight,keepaspectratio]{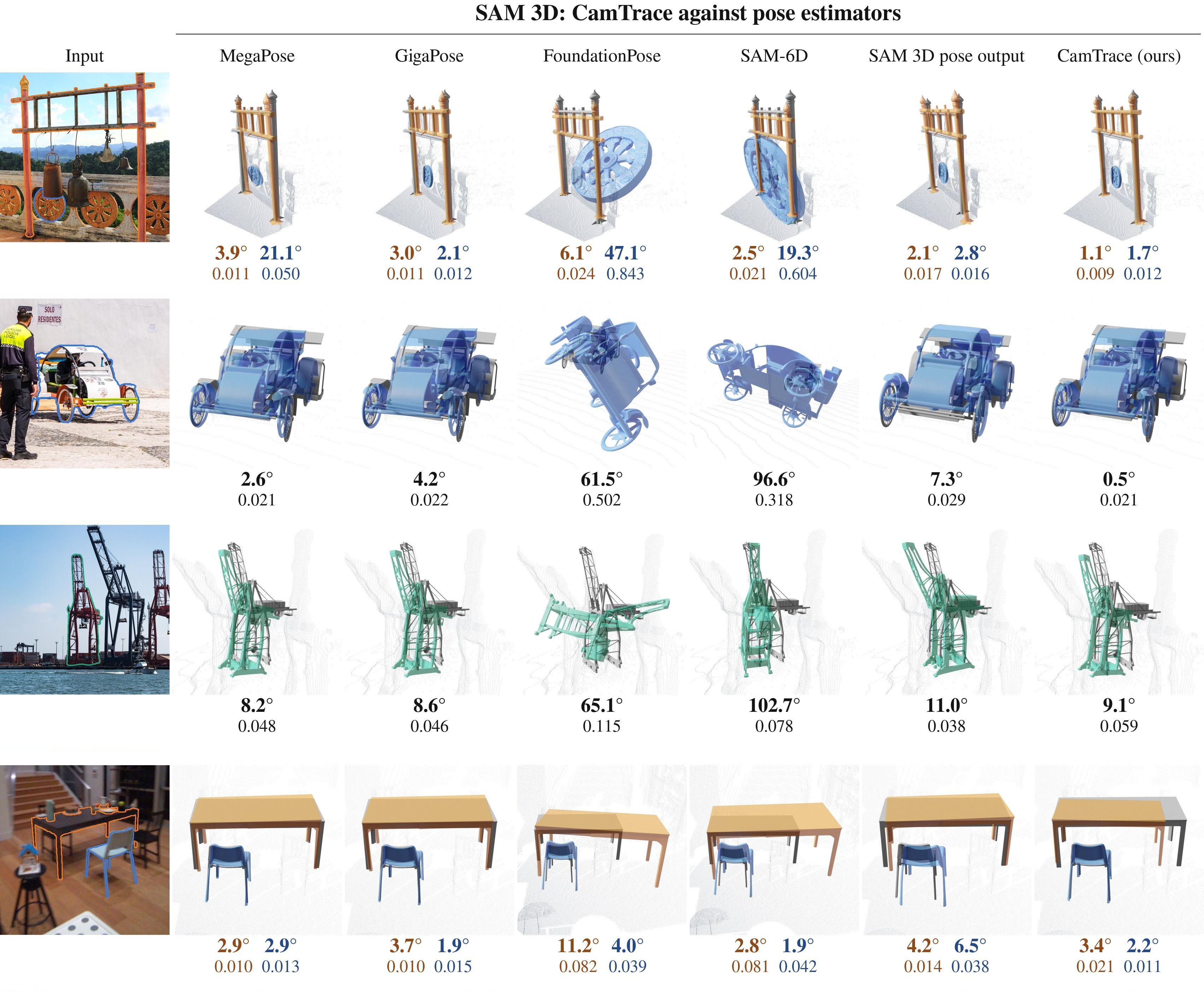}
\caption{\textbf{CamTrace against pose estimators on SAM~3D meshes.} MegaPose~\cite{megapose}, GigaPose~\cite{gigapose}, FoundationPose~\cite{foundationpose}, SAM-6D~\cite{sam6d}, the SAM~3D pose output, and CamTrace place the same SAM~3D~\cite{sam3d} mesh, so columns differ only in pose. Grey: true mesh. Colour: placed mesh. Numbers: ICP-Rot (top) and ADD-S (bottom) for each object. Top three rows: SA-3DAO. Bottom row: ADT.}
\label{fig:s:qual_sam3d}
\end{figure*}

\begin{figure*}[p]
\centering
\includegraphics[width=0.8568\textwidth,height=0.93\textheight,keepaspectratio]{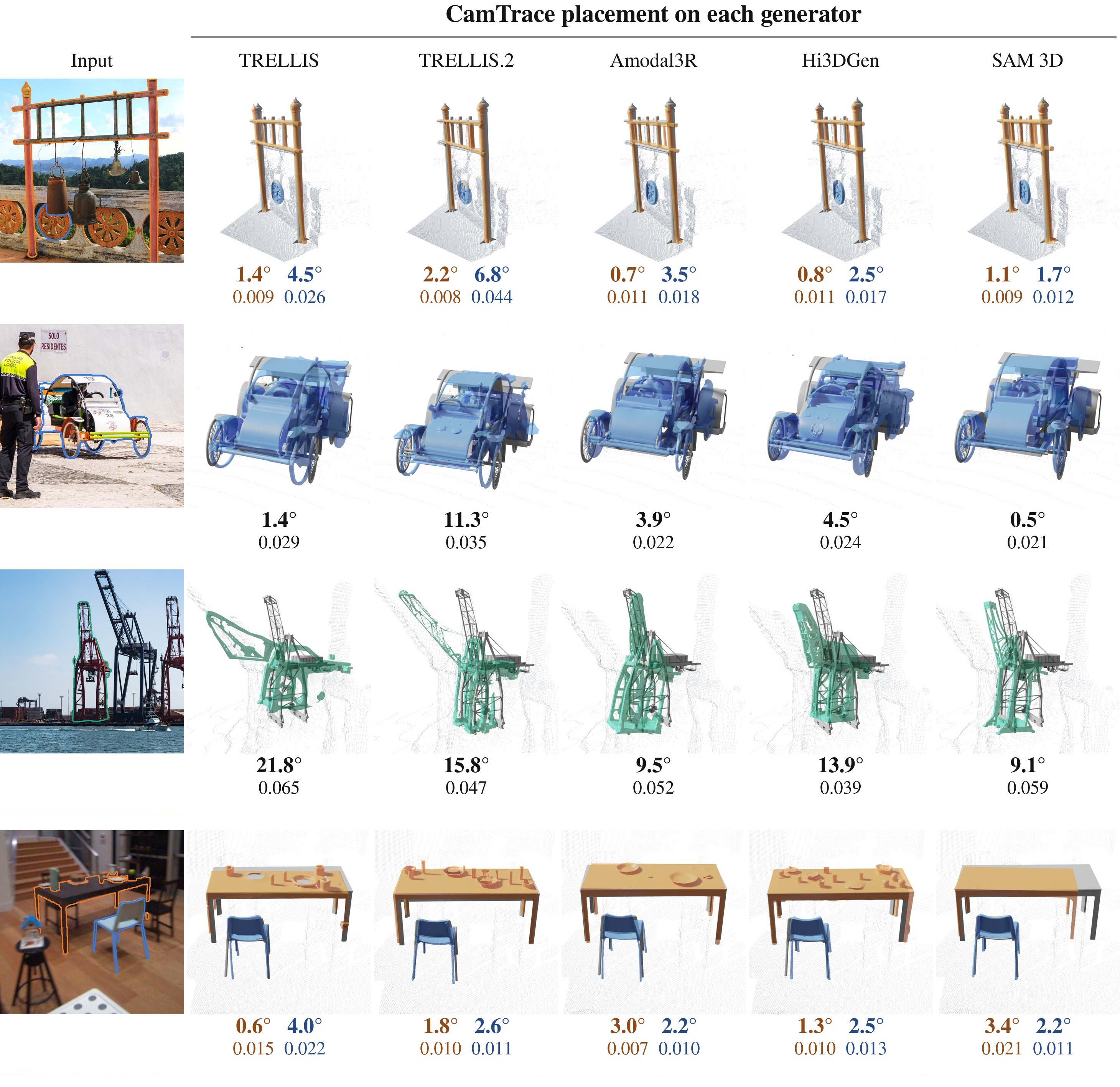}
\caption{\textbf{CamTrace with all five generators.} CamTrace places the meshes of TRELLIS~\cite{trellis}, TRELLIS.2~\cite{trellis2}, Amodal3R~\cite{amodal3r}, Hi3DGen~\cite{hi3dgen}, and SAM~3D~\cite{sam3d}. Grey: true mesh. Colour: placed mesh. Numbers: ICP-Rot (top) and ADD-S (bottom) for each object. Top three rows: SA-3DAO. Bottom row: ADT.}
\label{fig:s:qual_gens}
\end{figure*}

%% file: appendix/fig/sC_scene_float.tex
\begin{figure*}[p]
\centering
\newcommand{\sceneblank}[1]{%
  \begin{minipage}[t]{0.28\textwidth}\centering
    {\footnotesize #1}\\[1pt]
    \begin{tikzpicture}\path[use as bounding box] (0,0) rectangle (\linewidth,0.75\linewidth);
      \draw[black!20, fill=black!3] (0,0) rectangle (\linewidth,0.75\linewidth);
      \draw[black!20] (0,0) -- (\linewidth,0.75\linewidth) (0,0.75\linewidth) -- (\linewidth,0);
      \node[fill=black!3, inner sep=2pt, text=black!55] at (0.5\linewidth,0.375\linewidth) {\scriptsize not available};
    \end{tikzpicture}\\[-1pt]
    {\footnotesize --}
  \end{minipage}}
{\fontsize{9.33}{11.2}\selectfont\bfseries SAM~3D: CamTrace against pose estimators}\\[-2pt]
\rule{\textwidth}{0.4pt}\\[3pt]
\begin{minipage}[t]{0.28\textwidth}\centering
    {\footnotesize MegaPose}\\[1pt]
    \includegraphics[width=\linewidth]{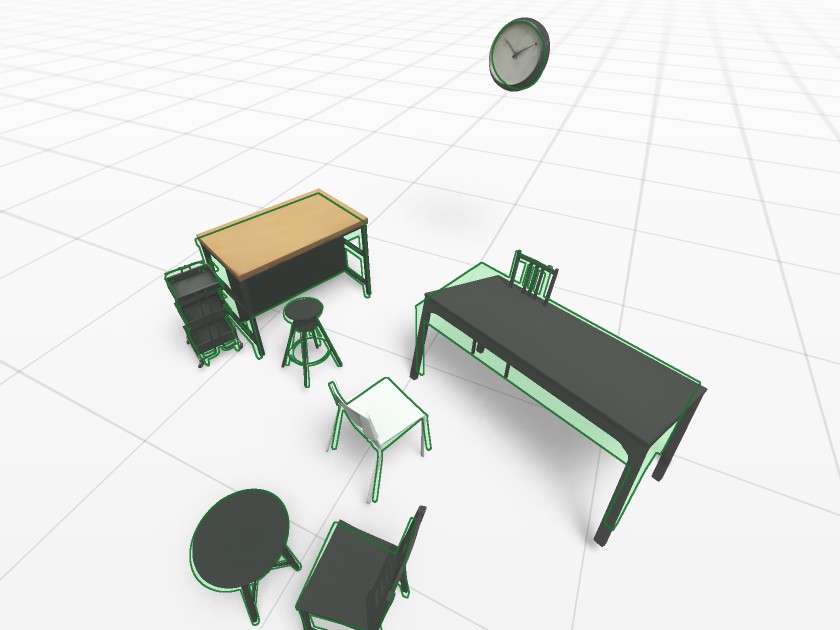}\\[-1pt]
    {\footnotesize 7.4$^\circ$}
  \end{minipage}\hfill
\begin{minipage}[t]{0.28\textwidth}\centering
    {\footnotesize GigaPose}\\[1pt]
    \includegraphics[width=\linewidth]{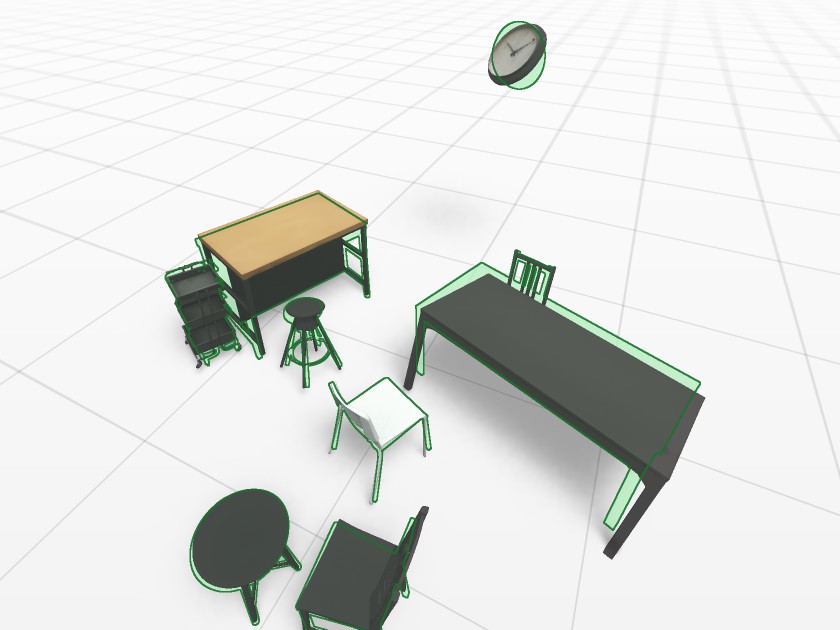}\\[-1pt]
    {\footnotesize 10.2$^\circ$}
  \end{minipage}\hfill
\begin{minipage}[t]{0.28\textwidth}\centering
    {\footnotesize FoundationPose}\\[1pt]
    \includegraphics[width=\linewidth]{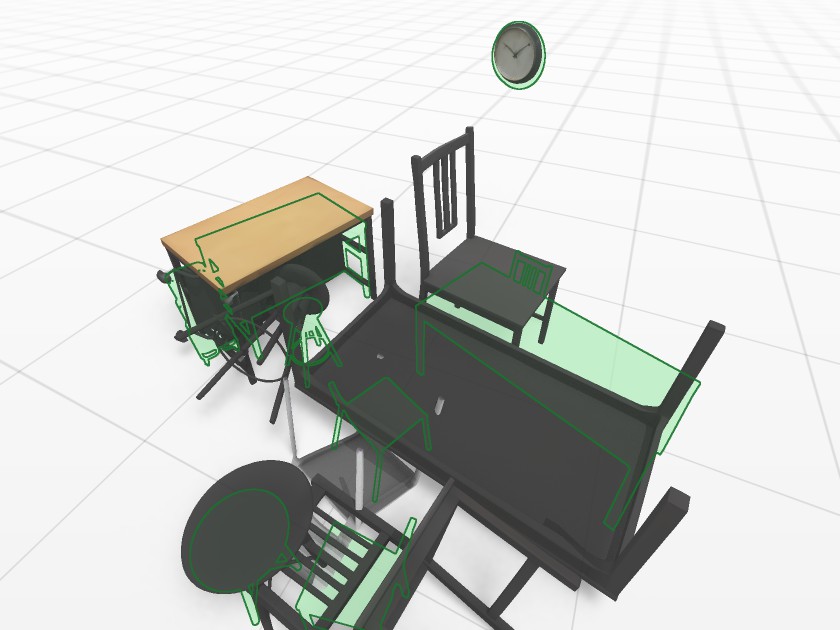}\\[-1pt]
    {\footnotesize 33.0$^\circ$}
  \end{minipage}\\[9pt]
\begin{minipage}[t]{0.28\textwidth}\centering
    {\footnotesize SAM-6D}\\[1pt]
    \includegraphics[width=\linewidth]{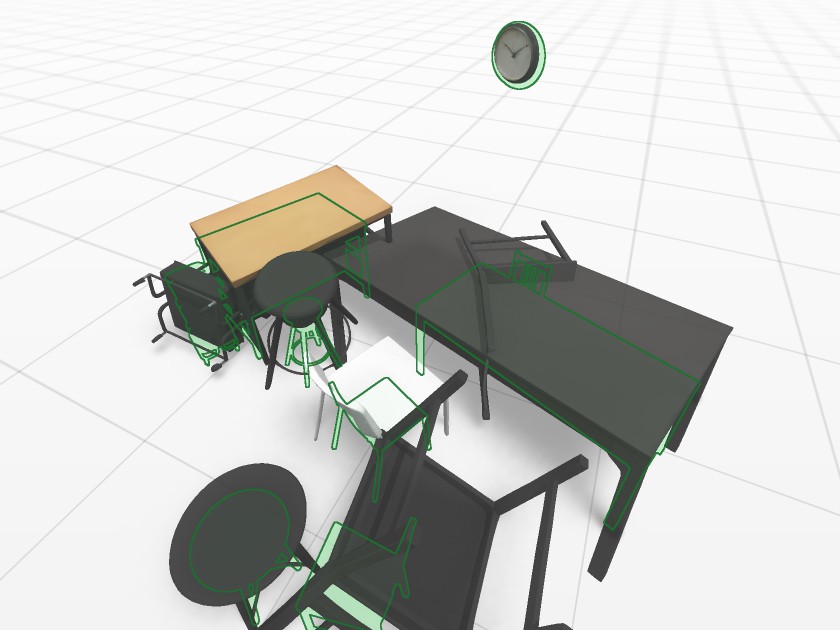}\\[-1pt]
    {\footnotesize 31.4$^\circ$}
  \end{minipage}\hfill
\begin{minipage}[t]{0.28\textwidth}\centering
    {\footnotesize SAM~3D Pose Output}\\[1pt]
    \includegraphics[width=\linewidth]{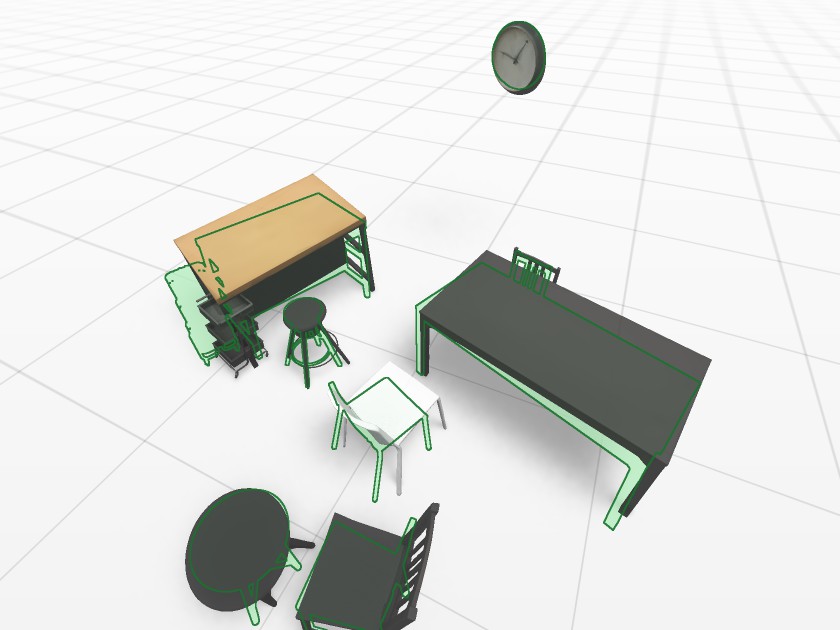}\\[-1pt]
    {\footnotesize 10.9$^\circ$}
  \end{minipage}\hfill
\begin{minipage}[t]{0.28\textwidth}\centering
    {\footnotesize \textbf{CamTrace (ours)}}\\[1pt]
    \includegraphics[width=\linewidth]{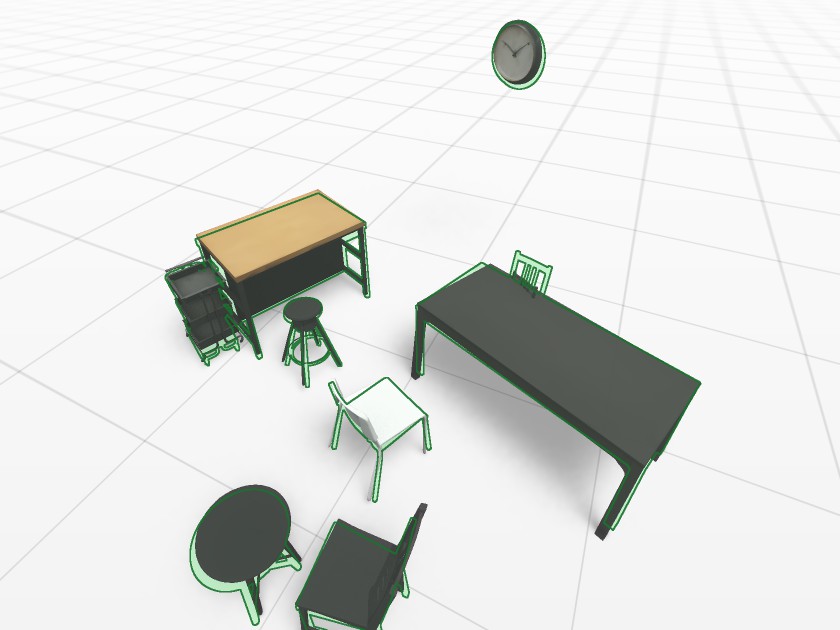}\\[-1pt]
    {\footnotesize \textbf{5.8}$^\circ$}
  \end{minipage}\\[6pt]
\vspace{8pt}
{\fontsize{9.33}{11.2}\selectfont\bfseries Amodal3R: CamTrace against pose estimators}\\[-2pt]
\rule{\textwidth}{0.4pt}\\[3pt]
\begin{minipage}[t]{0.28\textwidth}\centering
    {\footnotesize MegaPose}\\[1pt]
    \includegraphics[width=\linewidth]{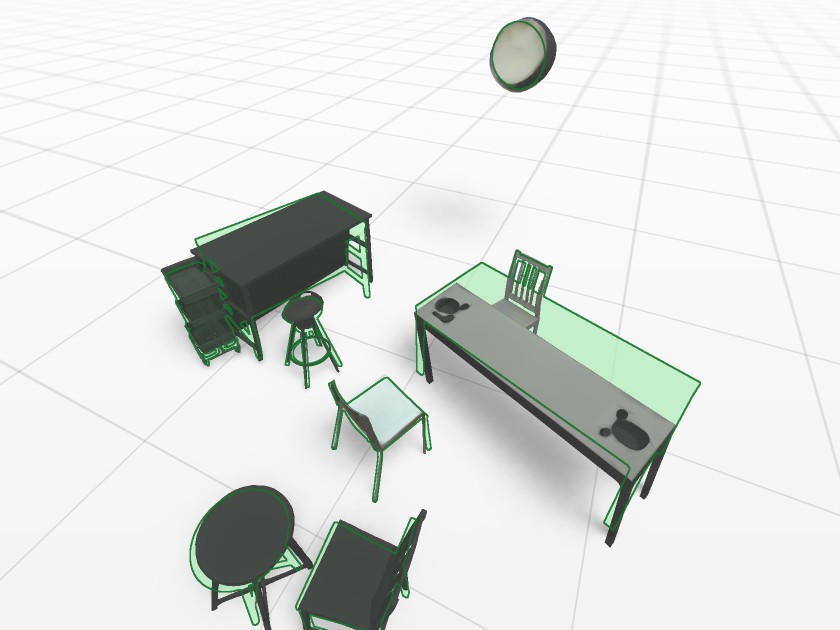}\\[-1pt]
    {\footnotesize 10.2$^\circ$}
  \end{minipage}\hfill
\begin{minipage}[t]{0.28\textwidth}\centering
    {\footnotesize GigaPose}\\[1pt]
    \includegraphics[width=\linewidth]{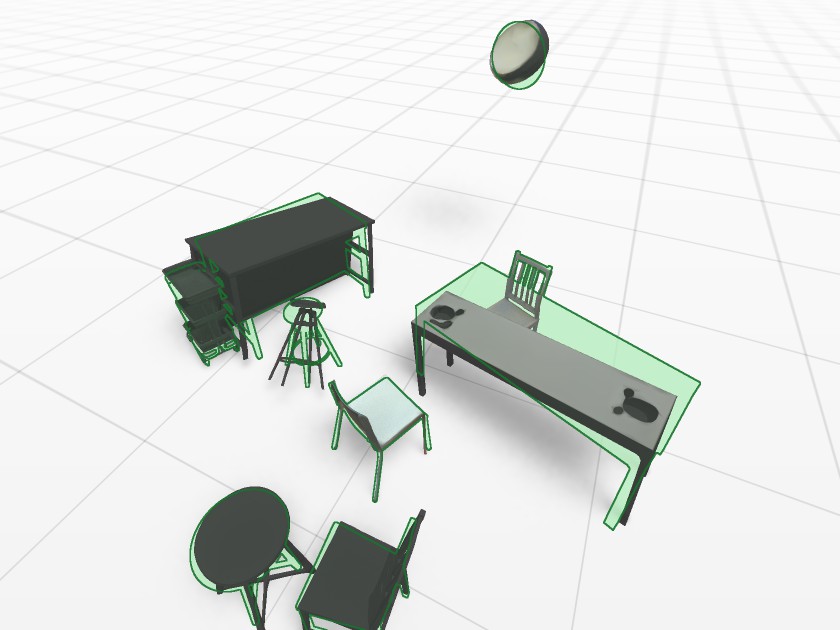}\\[-1pt]
    {\footnotesize 13.9$^\circ$}
  \end{minipage}\hfill
\begin{minipage}[t]{0.28\textwidth}\centering
    {\footnotesize FoundationPose}\\[1pt]
    \includegraphics[width=\linewidth]{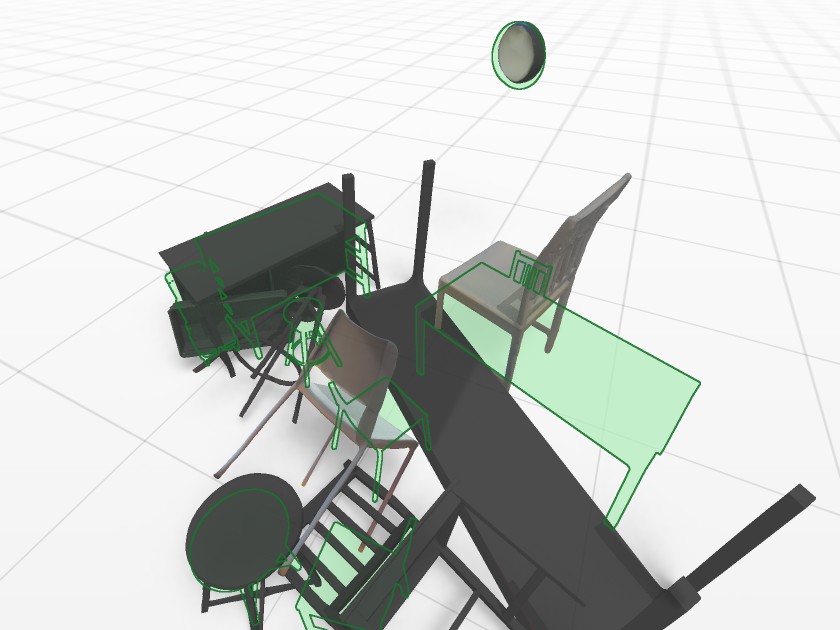}\\[-1pt]
    {\footnotesize 52.9$^\circ$}
  \end{minipage}\\[9pt]
\begin{minipage}[t]{0.28\textwidth}\centering
    {\footnotesize SAM-6D}\\[1pt]
    \includegraphics[width=\linewidth]{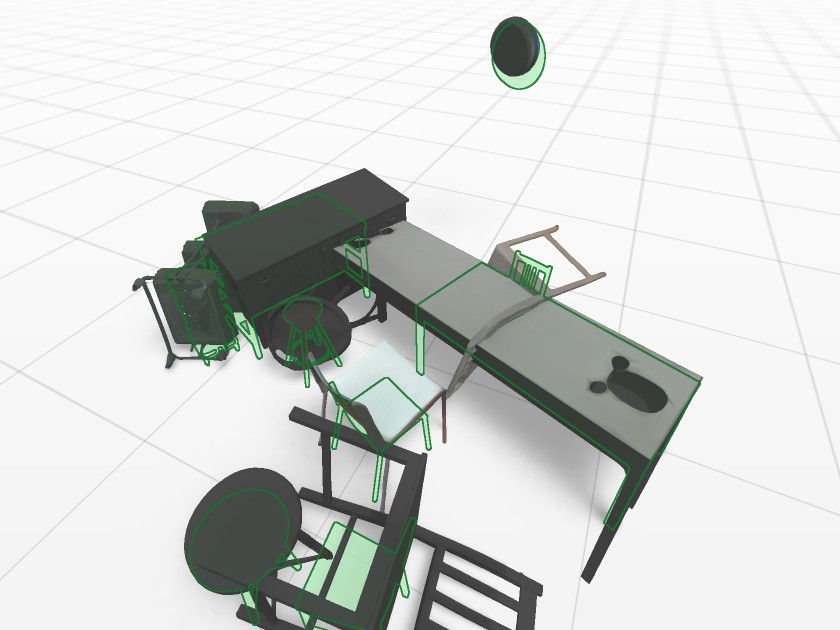}\\[-1pt]
    {\footnotesize 32.0$^\circ$}
  \end{minipage}\hfill
\sceneblank{SAM~3D Pose Output}\hfill
\begin{minipage}[t]{0.28\textwidth}\centering
    {\footnotesize \textbf{CamTrace (ours)}}\\[1pt]
    \includegraphics[width=\linewidth]{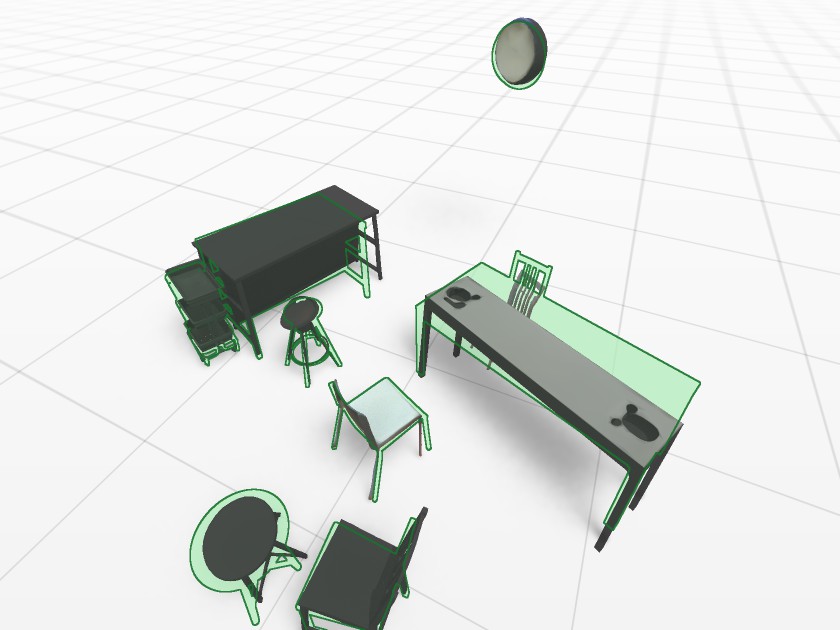}\\[-1pt]
    {\footnotesize \textbf{9.6}$^\circ$}
  \end{minipage}
\caption{\textbf{Composing a full ADT scene.}
Each method places the same nine generated meshes of one kitchen photo, once with SAM~3D and once with Amodal3R meshes.
Green outline: true pose. Number: mean ICP-Rot over the nine objects. Amodal3R has no pose output of its own.
FoundationPose and SAM-6D flip several objects. CamTrace has the lowest mean error with both generators.}
\label{fig:s:scene}
\end{figure*}